\documentclass[11pt]{article}

\providecommand{\PaperRevisionMode}{final}
\usepackage{paper}
\usepackage{fontawesome5}

\graphicspath{{figures/}}

\title{EpiParamAgent: Automating Systematic Reviews of Epidemiological Parameters}

\hypersetup{pdftitle={EpiParamAgent: Automating Systematic Reviews of Epidemiological Parameters}}

\newcommand{\affiliations}{%
\begin{minipage}{0.82\textwidth}
{\small\color{EpiParamAgentMuted}\raggedright\hyphenpenalty=10000\exhyphenpenalty=10000
\begin{enumerate}[label=\arabic*, align=left, labelwidth=1.1em, labelsep=0.25em, leftmargin=1.35em, itemsep=0.18em, topsep=0.2em, parsep=0pt]
\item School of Computer Science, Shanghai Jiao Tong University, Shanghai, China
\item Shanghai Artificial Intelligence Laboratory, Shanghai, China
\item WHO Collaborating Centre for Infectious Disease Epidemiology and Control, School of Public Health, Li Ka Shing Faculty of Medicine, The University of Hong Kong, Hong Kong Special Administrative Region, China
\item West China School of Public Health and West China Fourth Hospital, Sichuan University, Chengdu, China
\item School of Airspace Science and Engineering, Shandong University, Weihai, China
\item Department of Statistics and Data Science, College of Science, Southern University of Science and Technology, Shenzhen, China
\item Institute for Health Transformation, School of Health and Social Development, Deakin University, Melbourne, Australia
\item Department of Computer Science, Aalto University, Espoo, Finland
\item Center for Computational Social Science, Kobe University, Kobe, Japan
\item School of Cybersecurity,  Northwestern Polytechnical University, Xi'an, China
\end{enumerate}}%
\end{minipage}%
}

\date{}

\begin{document}

\noindent\hspace*{0.04\textwidth}%
\begin{minipage}{0.96\textwidth}
\begingroup
{\color{EpiParamAgentInk}\fontsize{16}{20}\selectfont\sffamily\bfseries\hyphenpenalty=10000\exhyphenpenalty=10000 EpiParamAgent: Automating Systematic Reviews of\\ Epidemiological Parameters\par}%
\vspace{0.8em}%
{\color{black}\small
Haoyang~Yan\textsuperscript{1,2,\textdagger}, Zengyang~Shao\textsuperscript{3,\textdagger}, Yuan~Bai\textsuperscript{4,\textdagger}, Dong~Li\textsuperscript{5}, Guanhua~Chen\textsuperscript{6}, Eric~HY~Lau\textsuperscript{7}, Petter~Holme\textsuperscript{8,9},\\
Zhen~Wang\textsuperscript{10},
Yanqing~Hu\textsuperscript{6}, Benjamin~J.~Cowling\textsuperscript{3}, Jay~Pan\textsuperscript{4,*}, Shuyue~Hu\textsuperscript{1,2,*} and Zhanwei~Du\textsuperscript{3,*}\par}%
\endgroup
\vspace{\dimexpr0.25em+4pt\relax}%
{\raggedright\footnotesize\textsuperscript{*}\textbf{Corresponding authors:}
\mbox{Jay Pan (panjie.jay@scu.edu.cn)},
\mbox{Shuyue Hu (shuyuehu217@gmail.com)},
\mbox{Zhanwei Du (duzw@sustech.edu.cn)}\par}%
\vspace{5.2pt}%
\vspace{0.3em}%
\affiliations
\end{minipage}

\begingroup
\renewcommand{\thefootnote}{}
\begin{NoHyper}
\footnotetext{\textsuperscript{\textdagger}Haoyang Yan, Zengyang Shao and Yuan Bai contributed equally.}
\end{NoHyper}
\endgroup

\begin{abstract}
Timely estimates of epidemiological parameters, such as serial interval and reproduction number, are critical for informing public health decisions, particularly during disease outbreaks.
However, systematic reviews used to synthesize  these parameters remain labor-intensive and time-consuming. Here, we developed \epiparamagent{}, a large language model (LLM)-based agent that automates the systematic review workflow from a user-specified Boolean query to final parameter estimation, without human intervention. 
Evaluated on 22 published systematic reviews of COVID-19 and mpox, collectively comprising 12,758 records, \epiparamagent{} completed each review workflow within hours, while producing parameter estimates that closely matched those reported in the source reviews. For COVID-19, the mean absolute errors were 0.19 days for serial interval, 0.47 for reproduction number, and 0.54 percentage points for fatality rate; the corresponding errors for mpox were 1.20 days, 0.02, and 1.54 percentage points, respectively.
\epiparamagent{} identified most studies included in the source reviews while substantially reducing screening workload, and parameter estimates improved further when it was supplied with the source-review study sets. Together, these findings indicate that LLM-based agents could enable timely, continuously updated evidence synthesis while allowing experts to focus on domain-specific judgment, interpretation, and validation.

\end{abstract}

\vspace{-20pt}%
\section{Introduction}
During disease outbreaks, scientific evidence accumulates rapidly as studies emerge across diverse populations, settings, and analytical approaches. However, the central challenge for public health decision-making is often not the lack of evidence, but the ability to rapidly transform this growing and heterogeneous evidence base into reliable epidemiological parameters. Parameters such as serial interval, reproduction number, and fatality rate provide quantitative measures of transmission speed, transmission potential, and disease severity, informing transmission modeling, intervention design, and healthcare resource allocation\cite{ref1,ref2,ref3,ref4}. Timely synthesis of these parameters is therefore essential during outbreaks, when decisions must often be made within narrow windows despite evolving evidence.

Systematic reviews provide a structured and transparent approach for estimating epidemiological parameters by integrating evidence across populations, study periods, case definitions, and analytical assumptions\cite{ref5,ref6}. However, conventional human-led systematic review workflows rely heavily on tedious manual evidence processing, limiting the speed at which rapidly accumulating and heterogeneous evidence can be transformed into epidemiological parameters\cite{ref8,clark2021}. Literature screening often begins with thousands of retrieved records, while only a small fraction ultimately satisfy predefined eligibility criteria\cite{ref8}. After screening, data extraction remains highly labor-intensive, requiring reviewers to identify relevant parameters across full texts, figures, tables, and supplementary materials, interpret heterogeneous reporting formats, and standardize evidence for quantitative synthesis.
Even with automation tools, an eight-member team took 7~weeks to complete a systematic review that screened 4,637 records and included 48 studies\cite{kingsleysmith2024leadership}.
Such labor-intensive workflows create a gap between rapidly accumulating epidemiological evidence and the availability of reliable parameter estimates during outbreaks.

Artificial intelligence has increasingly been explored to accelerate systematic review workflows\cite{ref9,ref40,ref41}. Earlier machine learning approaches reduced reviewer workload through automated study prioritization and structured extraction, but often relied on predefined rules, keywords, or task-specific supervision\cite{ref42,ref43,ref44}. The emergence of large language models (LLMs) has opened new opportunities, given their ability to interpret and reason over scientific text and follow complex instructions. Initial efforts primarily focused on literature screening (e.g., ReviewCopilot)\cite{ref52,ref30,ref55}, while subsequent studies also explored their use in data extraction\cite{lai2025extraction,gartlehner2025extraction,ishikane2026extraction}. However, evidence regarding the reliability of LLM-based data extraction remains mixed, with reported accuracy varying substantially across studies and data types\cite{li2026extraction,jansen2025extraction}, particularly when articles report multiple populations, outcomes, or related measures\cite{cassell2025islar,yun2024numerical}. Recent systems, such as LEADS, have extended support to multiple stages of systematic review\cite{ref7,ref14}. Nevertheless, these systems still rely on human involvement, and have been evaluated only at the level of individual stages, rather than in a fully automated setting. In particular, whether LLM-based agents can independently conduct the complete workflow and reliably produce review-level epidemiological parameter estimates remains an open question.

Here we developed \epiparamagent{}, an LLM-based agent that, given a user-specified Boolean query, autonomously conducts the systematic review workflow through literature retrieval, screening, data extraction, and parameter synthesis. We evaluated \epiparamagent{} using 22 published systematic reviews of COVID-19 and mpox, comprising 12,758 candidate records and 668 eligible studies across three major epidemiological parameters: serial interval, reproduction number, and fatality rate. Across diseases and parameter types, the agent recovered the main parameter estimates reported in the reviews with relatively small deviations. Examination of individual stages further showed that \epiparamagent{} achieved high recall of eligible studies while substantially reducing the number of records requiring screening compared with manual review. To approximate expert verification after automated screening, we provided \epiparamagent{} with the studies included in the source reviews, which yielded parameter estimates that more closely matched the reported values.
Together, these findings demonstrate the feasibility of using LLM-based agents to fully automate systematic reviews of epidemiological parameters, making outbreak evidence synthesis more timely and scalable while allowing public health experts to focus on interpretation, validation, and evidence-informed decision-making.

\begin{figure}[!t]
  \centering
  \includegraphics[width=\textwidth]{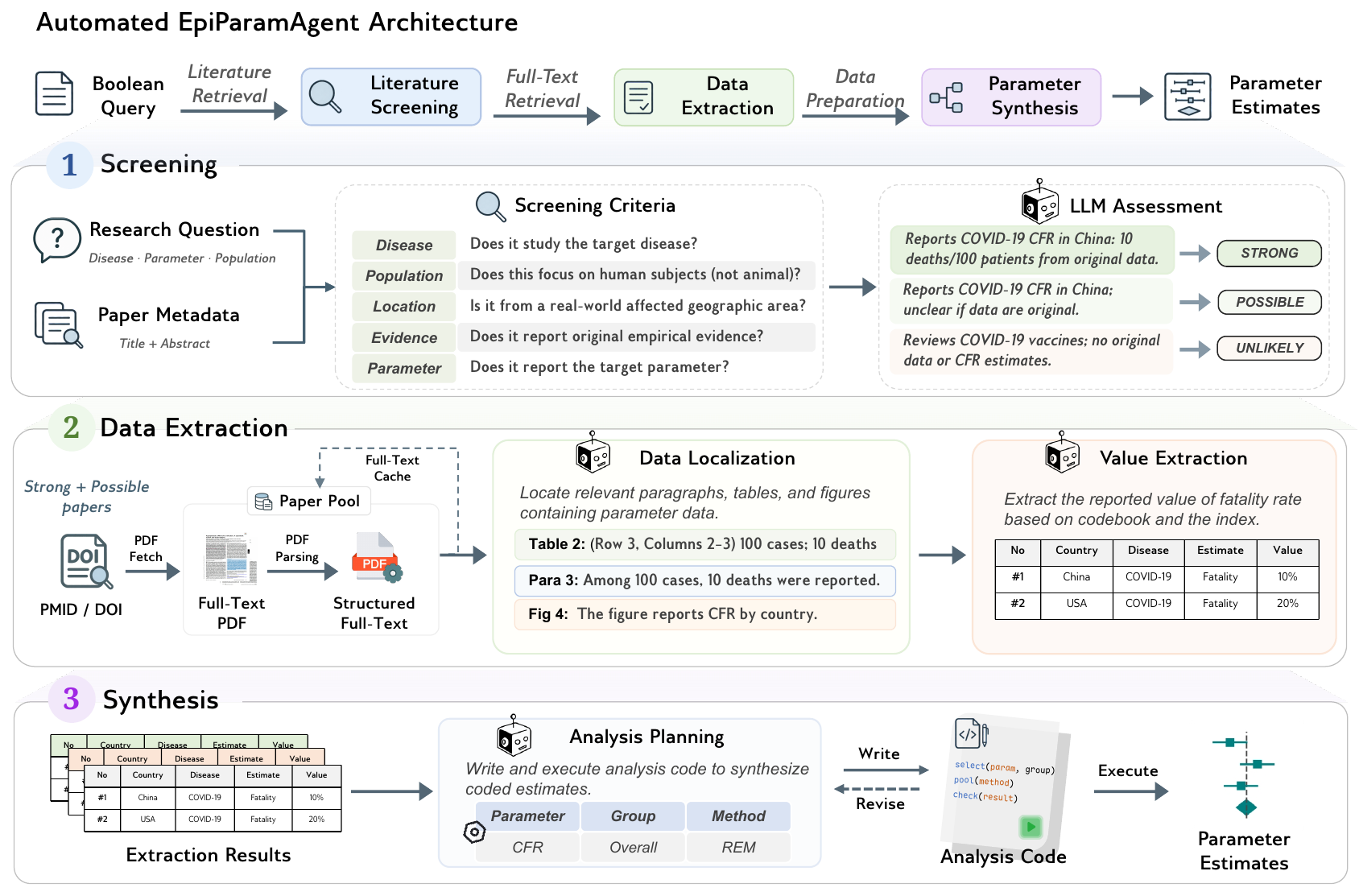}
  \caption{ \textbf{\epiparamagent{} automates systematic reviews of epidemiological parameters from a user-specified Boolean query.} First, the agent retrieves candidate records from PubMed and screens titles, abstracts, and bibliographic metadata against five eligibility dimensions: disease, population, location, empirical evidence, and target parameter. Records are classified as Strong, Possible, or Unlikely, with Strong and Possible records advanced to full-text analysis. Available open-access full texts are then retrieved automatically. Next, using specialized PDF parsing tools, the agent identifies relevant evidence in text, tables, and figures, and extracts parameter values using an agent-generated structured codebook.  Finally, the agent leverages domain-specific skills to formulate an analysis plan, generates and executes Python or R code, and iteratively refines the code based on execution feedback to produce parameter estimates and, where supported, uncertainty intervals.}
  \label{fig:pipeline}
\end{figure}
\section{Results}
\epiparamagent{} automated the entire systematic review workflow (Figure~\ref{fig:pipeline});
starting with a specified Boolean query, \epiparamagent{} automatically retrieved candidate records from PubMed, screened titles and abstracts, retrieved the full texts of studies retained after screening when openly accessible, extracted the target epidemiological parameters, and synthesized the extracted evidence to produce final parameter estimates. It did so by planning and orchestrating specialized tools and skills for literature retrieval, full-text processing, and parameter synthesis, while generating and executing code to integrate the extracted evidence (see Methods).

To evaluate \epiparamagent{}, we constructed a dataset using 22 published systematic reviews of infectious disease outbreaks, comprising 13 reviews of COVID-19 and 9 of mpox (see Methods). These reviews covered three major epidemiological parameters: serial interval, reproduction number, and fatality rate. Using the original search strategies reported in these reviews, we retrieved 12,758 PubMed records, of which 668 studies were included in the original reviews. For each review, we manually extracted the primary parameter estimate reported by the authors to serve as the reference standard, yielding a total of 22 estimates: 9 for serial interval, 6 for reproduction number, and 7 for fatality rate. Details of the included reviews and corresponding parameter estimates reported in these reviews are provided in Supplementary Tables~\ref{tab:benchmark-description} and~\ref{tab:coding-estimate-selection}. Unless otherwise specified, all experiments were conducted using Qwen3.6-Plus as the backbone LLM.

\subsection{Accurate and Efficient Automated Parameter Estimation}

\begin{figure}[!tp]
  \centering
  \includegraphics[width=0.98\textwidth]{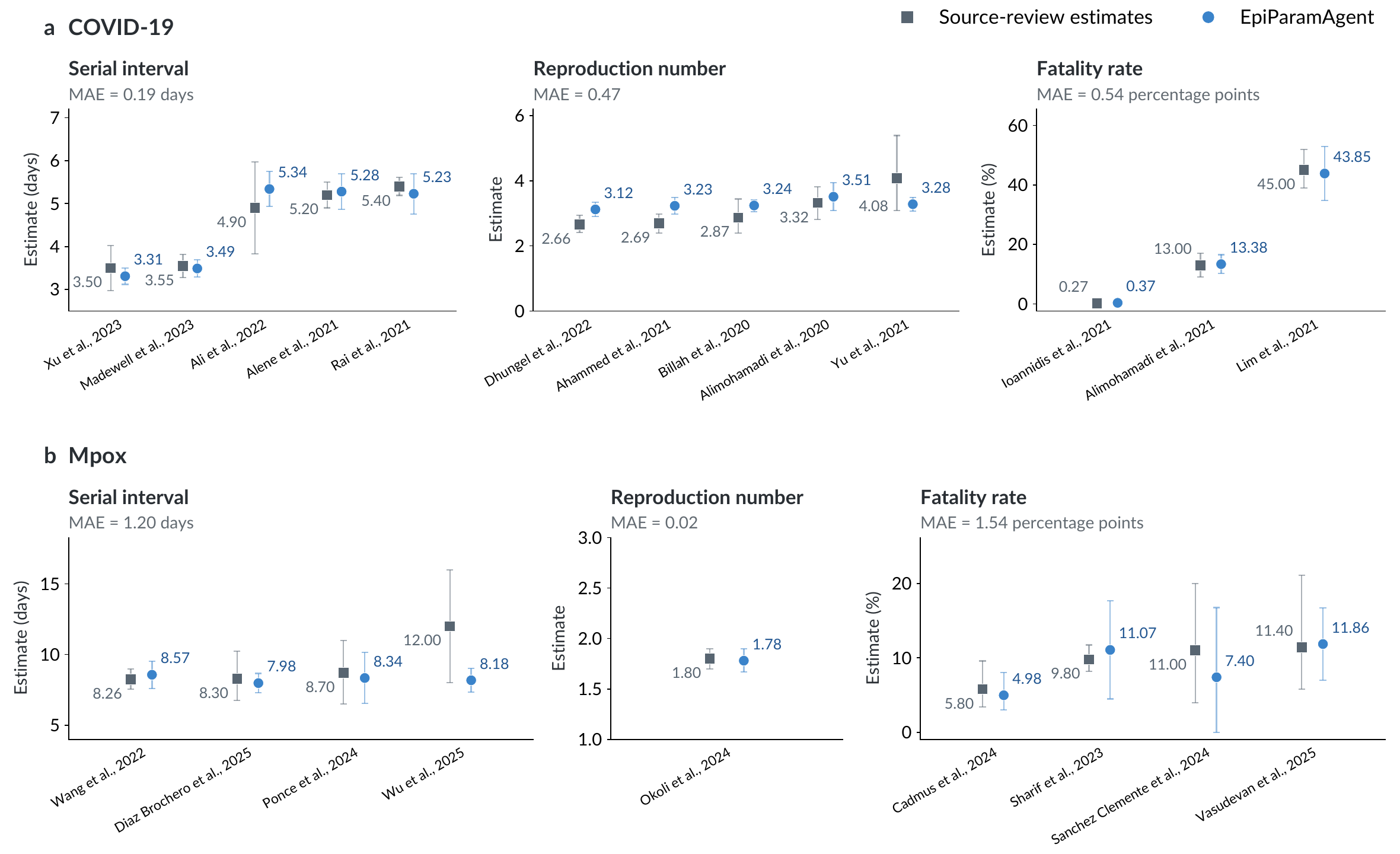}
  \caption{\textbf{\epiparamagent{} produced parameter estimates that closely matched the reference estimates reported in the source reviews across diseases and parameter types.} Gray squares denote source-review estimates, blue circles denote \epiparamagent{} estimates, and vertical bars show 95\% confidence intervals. Mean absolute error (MAE) is calculated as the mean absolute difference between the estimates produced by \epiparamagent{} and the corresponding source-review estimates.}
  \label{fig:coding-overall}
\end{figure}

\epiparamagent{} produced parameter estimates that closely agreed with the reference estimates reported in the source reviews across diseases and parameter types (Figure~\ref{fig:coding-overall}). Of the 21 source reviews with available 95\% confidence intervals for the reference estimates (all except Ioannidis et al., 2021), the agent's estimates fell within the corresponding intervals for 19 reviews. To further quantify the agreement, we calculated the mean absolute error (MAE) between the estimates obtained by \epiparamagent{} and those reported in the source reviews (see \hyperref[sup:metric-definitions]{Supplementary Methods} for metric definitions). For COVID-19, the MAE was 0.19 days for serial interval, 0.47 for reproduction number, and 0.54 percentage points for fatality rate. For mpox, the corresponding MAEs were 1.20 days for serial interval, 0.02 for reproduction number, and 1.54 percentage points.

Beyond agreement with the source-review estimates, \epiparamagent{} completed all evaluated systematic reviews within hours (Supplementary Figure~\ref{fig:stage-time-cost}, \hyperref[sup:note4]{Supplementary Note 1}). Across the 22 reviews, spanning 59 to 2,253 candidate records, the time required to complete each review ranged from 16.7 to 499.8 minutes. Together, these results show that LLM-based agents can substantially automate systematic reviews, reducing completion time from the days or weeks typically required by manual workflows to a timescale of hours while maintaining close agreement with source-review estimates. This capability could enable more timely and scalable evidence synthesis, which is particularly critical during  disease outbreaks.

\begingroup
\setlength{\intextsep}{6pt}
\begin{figure}[!htb]
  \centering
  \includegraphics[width=\textwidth]{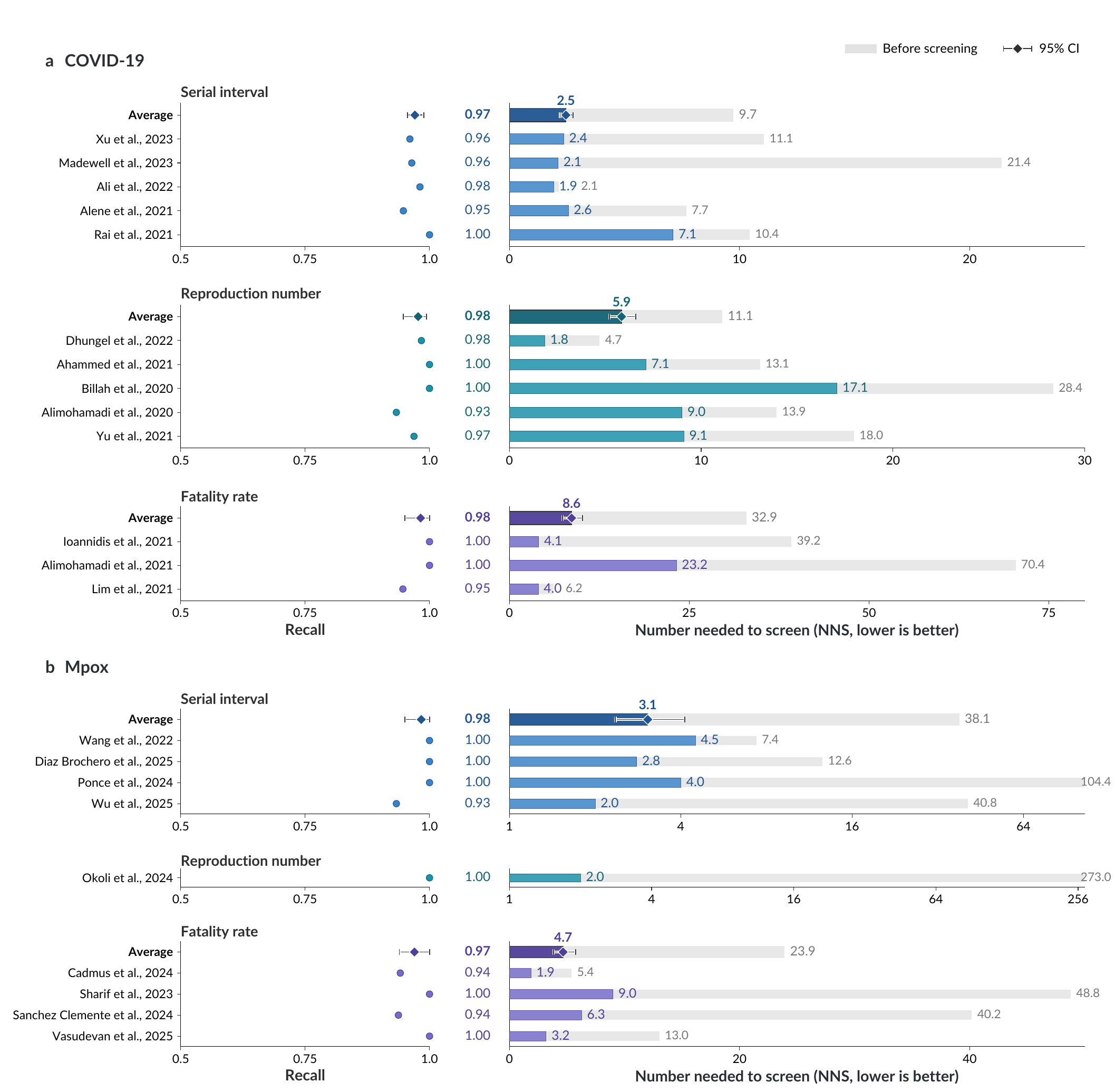}
  \caption{\textbf{Using title-and-abstract screening, \epiparamagent{} retained most studies included in the source reviews while substantially reducing the number of records for downstream processing.} Recall is the proportion of source-review included studies retained by the agent, whereas the number needed to screen (\nns{}) is the number of records retained for downstream processing per included study. Average rows report mean recall and pooled NNS (definitions in \hyperref[sup:metric-definitions]{Supplementary Methods}), with error bars indicating 95\% CIs.}
  \label{fig:screening-recall-nns}
\end{figure}
\endgroup

\subsection{Literature Screening with High Recall and Reduced Workload}

Having established the overall performance, we next examined individual stages of the systematic review workflow. We first focused on literature screening (Figure~\ref{fig:pipeline}, stage~1), as the studies retained at this stage form the evidence base for subsequent data extraction and parameter synthesis. Poor screening performance can therefore propagate to later stages, either by excluding relevant studies or by introducing unnecessary records for further processing.
We evaluated screening performance using two complementary metrics: recall, defined as the proportion of studies included in the source reviews that were retained by \epiparamagent{}, and the number needed to screen (NNS), defined as the number of records passed to downstream processing per included study.  Higher recall indicates fewer missed studies, while lower NNS indicates less downstream processing workload.  Definitions of the metrics are provided in the \hyperref[sup:metric-definitions]{Supplementary Methods}.

Across diseases and parameter types, \epiparamagent{} retained nearly all studies included in the source reviews while substantially reducing NNS (Figure~\ref{fig:screening-recall-nns}). 

For COVID-19, the average recall was 0.97 (95\% CI, 0.96--0.99) for serial interval, 0.98 (95\% CI, 0.95--0.99) for reproduction number, and 0.98 (95\% CI, 0.95--1.00) for fatality rate. Compared with screening all candidate records manually, \epiparamagent{} reduced the pooled NNS from  9.7 to 2.5 for serial interval, from 11.1 to 5.9 for reproduction number, and from 32.9 to 8.6 for fatality rate. Similar performance was observed for mpox, with average recalls of 0.98 (95\% CI, 0.95--1.00), 1.00, and 0.97 (95\% CI, 0.94--1.00) for serial interval, reproduction number, and fatality rate, respectively, while the pooled NNS decreased from 38.1 to 3.1, from 273.0 to 2.0, and from 23.9 to 4.7. This pattern was consistent across individual source reviews, indicating that \epiparamagent{} can substantially reduce the volume of literature requiring downstream processing while retaining nearly all relevant studies.

\begin{figure}[!htb]
  \centering
  \includegraphics[width=\textwidth]{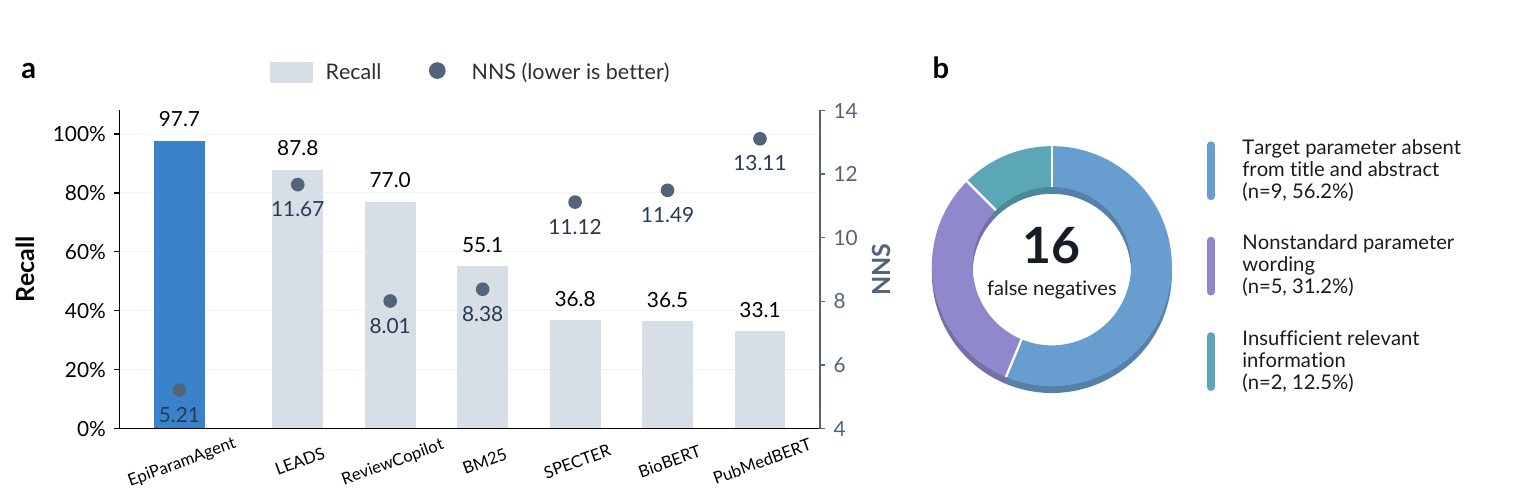}
  \captionsetup{skip=4pt}
  \caption{\textbf{ \epiparamagent{} achieved the highest recall and lowest screening workload among all evaluated methods, with only a small number of missed studies across a large-scale evaluation. }(a) Comparison of \epiparamagent{} with conventional screening approaches and LLM-based methods. Bars indicate recall of source-review included studies, and dots indicate the number needed to screen (NNS), defined as the number of records retained for downstream processing per included study. (b) Analysis of false-negative cases across 22 source reviews comprising 12,758 candidate records. Only 16 false negatives were identified during title-and-abstract screening, primarily involving letter- and news-type articles with missing or limited abstracts that provided insufficient information to determine eligibility.  }
  \label{fig:screening-model-comparison}
\end{figure}

Compared with other screening methods (Figure~\ref{fig:screening-model-comparison}a), \epiparamagent{} achieved a more favorable balance between recall and NNS. \epiparamagent{} achieved the highest mean recall (0.98) and the lowest NNS (5.21) across COVID-19 and mpox among all evaluated methods. The strongest comparison method in terms of mean recall, LEADS\cite{ref7}, achieved a mean recall of 0.88, but required more than twice as many records to be screened per included study (NNS = 11.67). ReviewCopilot~\cite{ref55} achieved a lower mean recall of 0.77 with an NNS of 8.01. The non-LLM-based methods, including BM25\cite{ref53}, SPECTER\cite{ref54}, BioBERT\cite{ref42}, and PubMedBERT\cite{ref43}, performed less well, with mean recall ranging from 0.33 to 0.55 and NNS ranging from 8.38 to 13.11. Overall, \epiparamagent{} achieved the strongest screening performance among the evaluated methods, retaining more relevant studies while passing fewer records to downstream processing.

To better understand the agent's remaining screening errors, we examined cases of false negatives and false positives (\hyperref[sup:note1]{Supplementary Note 2}). Across all 22 source reviews, \epiparamagent{} produced only 16 false negatives (Figure~\ref{fig:screening-model-comparison}b), i.e., studies included in the source reviews but excluded by the agent. These cases primarily involved letter- and news-type articles with missing or limited abstracts, likely because our agent performed title-and-abstract screening, which sometimes provided insufficient information to determine eligibility.  When full-text screening was applied to these cases, the number of false negatives decreased from 16 to 1. By contrast, \epiparamagent{} retained 2,744 false positives, i.e., records retained by the agent but not included in the source reviews. These cases typically occurred when titles and abstracts suggested potential eligibility but did not provide sufficient information for confident exclusion. However, false positives were less consequential: they increased downstream processing workload but did not remove potentially relevant evidence from subsequent stages. Moreover, the low NNS observed above indicates that this additional workload remained manageable.

\Needspace{4\baselineskip}
\subsection{Parameter Estimation  under Verified Study Inclusion}

Having evaluated literature screening, we then examined the downstream stages of data extraction and parameter synthesis (Figure~\ref{fig:pipeline}, stages~2 and~3). To isolate their performance from errors introduced during screening, we used the studies included in each source review as input, thereby providing \epiparamagent{} with the same evidence base used by the source review. This evaluation therefore assessed whether \epiparamagent{} could accurately extract the target parameters from the relevant studies and synthesize them into final estimates. It also approximated a human-in-the-loop workflow in which experts review the studies retained after model-based screening before \epiparamagent{} proceeds with data extraction and parameter synthesis.

\begin{figure}[htbp]
  \centering
  \includegraphics[width=\textwidth]{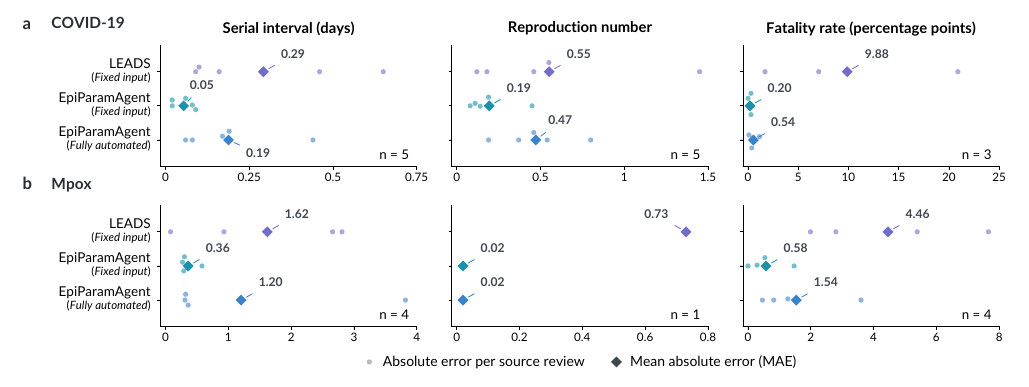}
  \caption{\textbf{Compared with LEADS, which was evaluated only using the studies included in the source reviews, \epiparamagent{} achieved lower parameter-estimation errors both under the same fixed-input setting and when operating fully autonomously. }In the fixed-input setting, LEADS and \epiparamagent{} used the studies included in each source review as input; in the fully automated setting, \epiparamagent{} started from a given Boolean query and automatically performed literature retrieval, screening, parameter extraction, and synthesis. Mean absolute error (MAE) was calculated against the corresponding estimates reported in the source reviews. Dots indicate the absolute error of each source review, and diamonds indicate the MAE within each disease--parameter group. }
  \label{fig:parameter-estimation-errors}
\end{figure}

Figure~\ref{fig:parameter-estimation-errors} compares \epiparamagent{} with LEADS, a method based on a fine-tuned language model, when both were provided with the same source-review included studies, together with the performance of \epiparamagent{} under the fully automated setting. With the fixed source-review evidence base, \epiparamagent{} achieved substantially closer agreement with the reference estimates than LEADS across diseases and parameter types. The difference was particularly pronounced for fatality rate, where \epiparamagent{} achieved substantially lower MAEs than LEADS: 0.20 versus 9.88 percentage points for COVID-19 and 0.58 versus 4.46 percentage points for mpox. Among the 22 source reviews, \epiparamagent{} showed a smaller absolute error than LEADS in 21 (Supplementary Table~\ref{tab:coding-compare-leads-detail}, \hyperref[sup:note2]{Supplementary Note 3}).

Providing the fixed source-review included studies also improved the performance of \epiparamagent{} relative to the fully automated setting.  For COVID-19, MAE decreased from 0.19 to 0.05 days for serial interval, from 0.47 to 0.19 for reproduction number, and from 0.54 to 0.20 percentage points for fatality rate. For mpox, MAE decreased from 1.20 to 0.36 days for serial interval and from 1.54 to 0.58 percentage points for fatality rate, while remaining at 0.02 for reproduction number. These results suggest that after automated screening, human verification of the included study set can further improve the accuracy of downstream extraction and synthesis, while preserving substantial automation of the systematic review workflow.

Notably, even in the fully automated setting, \epiparamagent{} achieved lower MAEs across diseases and parameter types than LEADS did when provided directly with the source-review included studies. In other words, \epiparamagent{} outperformed LEADS not only under matched evidence inputs, but also when independently executing the entire systematic review workflow from literature retrieval and screening to data extraction and parameter synthesis. This result highlights the potential of agentic design to more effectively leverage the capabilities of general-purpose LLMs, enabling strong performance on complex evidence-synthesis tasks without task-specific model fine-tuning.

\subsection{Robustness Across Backbone LLMs and Ablation Analyses of Key Agent Components}

We further evaluated our agent using DeepSeek-V4-Pro as an alternative backbone LLM. Overall, its parameter estimates showed generally close agreement with those reported in the source reviews. Across the six disease–parameter groups, MAEs were 0.53 and 0.96 days for serial interval, 0.17 and 0.10 for reproduction number, and 3.23 and 1.48 percentage points for fatality rate, for COVID-19 and mpox, respectively. The DeepSeek point estimates fell within 20 of the 21 reference intervals shown in Supplementary Figure~\ref{fig:e2e-backbones}. Its relative performance compared with Qwen3.6-Plus varied across individual reviews, with closer estimates in some cases but larger deviations in others (\hyperref[sup:note2]{Supplementary Note 3}).

We next conducted ablation analyses to examine the contributions of different components of \epiparamagent{} (\hyperref[sup:note3]{Supplementary Note 4}). For literature screening, we compared its five-dimensional relevance scoring approach with direct screening by the same backbone LLMs. Incorporating five-dimensional relevance scoring increased mean recall from 0.72 to 0.98 with Qwen3.6-Plus and from 0.71 to 0.91 with DeepSeek-V4-Pro (Supplementary Figure~\ref{fig:screening-workflow-ablation}a), demonstrating the benefit of structured relevance assessment over direct LLM-based screening.

For data extraction and parameter synthesis, we selected six source reviews, one for each disease–parameter combination, to evaluate the contributions of two key components. Removing either structured PDF parsing or relevant evidence identification increased MAE across all three parameter types with both backbone LLMs (Supplementary Figure~\ref{fig:screening-workflow-ablation}b). For example, bypassing PDF parsing increased fatality rate MAE from 0.88 to 4.23 percentage points with Qwen3.6-Plus and from 1.63 to 2.53 percentage points with DeepSeek-V4-Pro. Removing relevant evidence identification further increased fatality rate MAE to 1.66 and 5.48 percentage points, respectively.

\section{Discussion}
In this study, we developed and evaluated \epiparamagent{}, an LLM-based agent that autonomously conducts the systematic review workflow for epidemiological parameter estimation, from a user-specified Boolean query to a synthesized estimate (see \hyperref[sup:discussion]{Supplementary Discussion}). When evaluated against 22 published systematic reviews, \epiparamagent{} completed each review workflow within hours and produced estimates that closely agreed with those reported in the source reviews. This fully automated capability could shorten the interval between the publication of new evidence and its incorporation into epidemiological parameter estimates, helping address a recurring bottleneck during infectious disease outbreaks with rapidly expanding evidence bases~\cite{ref5,ref6,ref8}.

Our screening results suggest that \epiparamagent{} can use title-and-abstract screening as an efficient first pass, substantially reducing the number of records requiring downstream assessment while maintaining broad coverage of potentially relevant evidence. Full-text screening could further increase recall and reduce NNS, but at the cost of greater token use (Supplementary Table~\ref{tab:fulltext-screening-2x3}). Given this trade-off, records with missing abstracts could be prioritized for automated full-text assessment to reduce the risk of excluding relevant studies due to insufficient information at the initial screening stage. Furthermore, the improved parameter-estimation performance observed when \epiparamagent{} was provided with the studies included in the source reviews suggests that expert verification of the study set retained after automated screening, before data extraction and synthesis, could further improve downstream estimates while preserving substantial automation of the overall workflow.

Overall, \epiparamagent{} provides a foundation for more timely and scalable synthesis of epidemiological evidence. Extending the framework to support repeated searches and updated syntheses could help keep parameter estimates aligned with an evolving literature, moving epidemiological parameter synthesis toward a living systematic review model~\cite{elliott2017living}. By automating recurring, high-volume evidence-processing tasks, such systems could reduce manual workload and enable experts to concentrate on decisions that require methodological and domain judgment, such as defining the review scope and decision criteria, resolving uncertain cases, and interpreting the resulting estimates in context \cite{flemyng2025position,garner2016and}. This allocation of effort could support more frequent evidence updates while preserving the expert judgment needed to interpret and apply parameter estimates in epidemiological modeling and public health decision-making.

Several limitations should be considered. First, our evaluation dataset used the studies and parameter estimates reported in published source reviews as reference standards. The reported performance therefore reflects agreement with these reviews, which may themselves contain retrieval omissions or differences in eligibility interpretation. Second, parameter extraction and synthesis relied on accessible open-access full texts, excluding non-open-access sources (including some government reports) that may have been included in the source reviews. This difference in evidence coverage may have contributed to discrepancies between our estimates and the reference estimates. Finally, although \epiparamagent{} showed broadly consistent performance across multiple backbone LLMs, some variation between models remained. Evaluation across additional models would further characterize the framework's sensitivity to backbone choice.

\section{Methods}
We developed \epiparamagent{}, an LLM-based agent for automating systematic reviews, and constructed a dataset for its evaluation. This section first describes the construction of the evaluation dataset, followed by the design and implementation of \epiparamagent{}. Both the evaluation dataset and the agent's source code are publicly available (see Code and Data Availability for links). 

Although \epiparamagent{} was designed to execute the entire systematic review workflow autonomously, we also implemented an accompanying interface that allows users to visualize the process, inspect intermediate outputs, and perform human review at selected stages when needed (Supplementary Methods; Supplementary Figure~\ref{fig:human-loop-interface}). 

\subsection{Evaluation Dataset Construction}

We constructed an evaluation dataset from 22 published systematic reviews covering three major types of epidemiological parameters: serial interval, reproduction number, and fatality rate. Thirteen reviews focused on COVID-19 and nine on mpox. Source reviews were selected based on their relevance to the disease–parameter combinations of interest, the size of their underlying evidence bases, and publication in peer-reviewed journals.

For each source review, we reconstructed the corresponding candidate-record pool from PubMed using the Boolean search query and search period reported by the authors. When the original Boolean query was unavailable, we developed a query designed to approximate the original search strategy as closely as possible. The studies included in each source review for estimation of the target parameter served as the reference standard for evaluating literature screening. Across the 22 review-specific tasks, the reconstructed candidate pools comprised 12,758 records, of which 668 corresponded to studies included in the respective source reviews. Separately, we manually extracted the primary parameter estimate reported in each source review to serve as the reference estimate for evaluating data extraction and synthesis. 

Details of the included reviews and their corresponding target parameters are provided in Supplementary Tables~\ref{tab:benchmark-description} and~\ref{tab:coding-estimate-selection}.
The complete evaluation dataset is publicly available in our GitHub repository, including the candidate records retrieved for each review, the corresponding lists of studies included in the source reviews, and the reference parameter estimates used in our evaluation.

\subsection{Fully Automated \epiparamagent{}}
A conventional systematic review involves multiple stages, which are typically carried out by human reviewers. As illustrated in Figure~\ref{fig:pipeline}, \epiparamagent{} automates this  workflow, starting from a user-specified Boolean query and proceeding to final parameter estimation. It first retrieves candidate records from PubMed and screens them based on titles, abstracts, and available bibliographic metadata. Following title-and-abstract screening, the agent automatically retrieves available open-access full texts of the retained studies for downstream data extraction and parameter synthesis. It then extracts relevant parameter evidence and synthesizes the final estimates. Throughout the process, \epiparamagent{} autonomously orchestrates our preconfigured tools for literature retrieval and PDF parsing, alongside predefined skills for parameter synthesis, while generating and executing code without human intervention. We next detail two labor-intensive stages that constitute major bottlenecks in conventional systematic reviews and are specifically targeted by \epiparamagent{}.

\subsubsection{Literature Screening}
Given a pool of candidate records, \epiparamagent{} performed literature screening to retain potentially eligible studies while reducing the number of records requiring manual review. Each candidate record was screened using titles, abstracts and other available bibliographic metadata retrieved from PubMed. Full-text articles and auxiliary retrieval were not used at this stage. When an abstract was unavailable, screening was performed using the title alone; records that could not be confidently excluded from the available metadata were retained for downstream review.

The screening procedure used a structured prompt to assess each record across five predefined eligibility dimensions (Figure~\ref{fig:pipeline}, Stage 1; \hyperref[sup:methods]{the Supplementary Methods}): disease relevance, population relevance, location relevance, original empirical evidence, and target-parameter relevance. Disease relevance assessed whether the record investigated the target infectious disease. Population relevance assessed whether the study concerned human participants, human populations, or human-derived data. Location relevance assessed whether the study reported data from a real-world geographic setting relevant to the source review. Original empirical evidence assessed whether the article reported original empirical data or primary analysis, rather than only review, commentary, editorial, or theoretical content. Target-parameter relevance assessed whether the article reported, estimated, or plausibly contained the target epidemiological parameter.

Each dimension was scored from 0 to 4 and accompanied by a concise evidence-based rationale derived from the title and abstract. A score of 0 indicated no evidence of relevance, whereas a score of 4 indicated clear and direct evidence. Intermediate scores represented increasing levels of partial, indirect, or ambiguous evidence. These dimension-level scores were used to structure the assessment and improve transparency, rather than as standalone continuous eligibility outcomes. Based on these assessments, the agent classified each record as Strong, Possible, or Unlikely. Strong indicated clear evidence of relevance, Possible indicated plausible but incomplete or ambiguous evidence, and Unlikely indicated no plausible match to one or more eligibility criteria. Strong and Possible records were retained for downstream processing, whereas Unlikely records were excluded.

\subsubsection{Data Extraction and Synthesis}

\epiparamagent{} performed data extraction on retrieved open-access full-text articles to identify epidemiological parameter evidence and organize it into standardized extraction records. \epiparamagent{}  first parsed the retrieved PDF documents into structured representations using MinerU\cite{ref47}, preserving the organization of text, tables, and figure captions while reducing irrelevant layout noise and facilitating subsequent LLM-based extraction.
On the structured text representations, \epiparamagent{} adopted a two-stage extraction strategy. This design addresses the challenges of extracting epidemiological parameters from lengthy articles, where relevant evidence may be sparsely distributed across different sections, tables, figures, and supplementary materials, and a single article may report multiple estimates that differ in population, study period, or estimation method. In the data localization stage, \epiparamagent{} scanned the structured full text to identify passages, tables, and figure captions potentially containing the target parameter and recorded their locations in a structured index. In the value extraction stage, the agent used this index, together with the full text and a parameter-specific codebook, to extract the relevant parameter estimates and organize them into standardized extraction records. The codebook defined the required extraction fields and rules for distinguishing the target parameter from related epidemiological measures.
Each extraction record captured the parameter type, point estimate, uncertainty interval, and sample size or numerator and denominator where reported, along with contextual information such as the study population or subgroup, geographic setting, study period, estimation method, and location of the supporting evidence in the full text.

\epiparamagent{} performed parameter synthesis using the specified research question and standardized extraction records from the preceding stage. It first selected records matching the target parameter definition, study population, and grouping criteria, such as country, age group, or other population subgroups. The agent was equipped with predefined domain-specific skills covering epidemiological parameter definitions, meta-analysis methods, and statistical implementation in Python and R. It consulted relevant skills on demand to formulate an analysis plan specifying the target estimand, eligible estimates, required data transformations, and statistical methods. The agent then generated and executed Python or R code to implement the analysis, inspected execution outputs and results, and revised and reran the code as needed based on execution feedback. The final outputs included overall or subgroup-specific parameter estimates aligned with the research question, together with uncertainty intervals where supported by the available data and statistical methods.

\begingroup
\urlstyle{same}
\hypersetup{urlcolor=EpiParamAgentCitationBlue}
\section*{Data Availability}
The evaluation dataset is available via
\href{https://drive.google.com/drive/folders/1nydDX4i4YD5oCLWAsW5aCKmScNzeErys?usp=sharing}{Google Drive}.

\section*{Code Availability}
The source code is publicly available at
\url{https://github.com/Flesymeb/EpiParamAgent}.
\par\endgroup

\phantomsection
\addcontentsline{toc}{section}{References}
\bibliographystyle{unsrtnat-nodoi}
\bibliography{references}

\section*{Author Contributions}
Haoyang Yan, Zengyang Shao, and Yuan Bai contributed to constructing the evaluation dataset. Haoyang Yan developed the code. Haoyang Yan, Shuyue Hu, and Zhanwei Du designed the methods and experiments. Haoyang Yan, Zengyang Shao, Yuan Bai, Shuyue Hu, and Zhanwei Du contributed to writing the manuscript. Dong Li, Guanhua Chen, Eric HY Lau, Petter Holme, Zhen Wang, Yanqing Hu, Benjamin J. Cowling, and Jay Pan provided feedback on the methods and experiments.
Haoyang Yan, Zengyang Shao and Yuan Bai contributed equally.

\section*{Funding}
The authors received no specific funding for this work.

\section*{Competing Interests}
The authors declare no competing interests.

\clearpage

\setcounter{figure}{0}
\renewcommand{\figurename}{Supplementary Figure}
\renewcommand{\thefigure}{\arabic{figure}}
\setcounter{table}{0}
\renewcommand{\tablename}{Supplementary Table}
\renewcommand{\thetable}{\arabic{table}}

\phantomsection
\addcontentsline{toc}{section}{Supplementary Information}
{\centering\LARGE\sffamily\bfseries\color{EpiParamAgentInk}Supplementary Information\par}
\vspace{0.9\baselineskip}

\section*{Supplementary Methods}
\phantomsection\label{sup:methods}

\subsection*{Evaluation dataset}

For each source review, we reconstructed a PubMed candidate pool for literature screening using a Boolean query based on the reported search strategy. Across the 22 reviews, we retrieved 12,758 PubMed records, of which 668 were manually annotated as corresponding to studies included in the source reviews\cite{ref15,ref16,ref17,ref18,ref19,ref23,ref24,ref20,ref21,ref22,ref25,ref26,ref27,ref31,ref32,ref33,ref34,ref35,ref36,ref37,ref38,ref39}. Supplementary Figure~\ref{fig:benchmark-construction} shows how we constructed the evaluation dataset, and Supplementary Table~\ref{tab:benchmark-description} reports both counts for each source review.

To evaluate parameter extraction and synthesis, we used one manually extracted parameter estimate from each source review as the reference standard. We used the overall or primary pooled estimate when available and otherwise selected the estimate that best matched the stated synthesis objective of the source review. Supplementary Table~\ref{tab:coding-estimate-selection} lists the selected measures and the 22 reference estimates.

\begingroup
\setlength{\intextsep}{2pt}
\vspace{6pt}
\begin{figure}[H]
  \centering
  \includegraphics[width=0.9\textwidth]{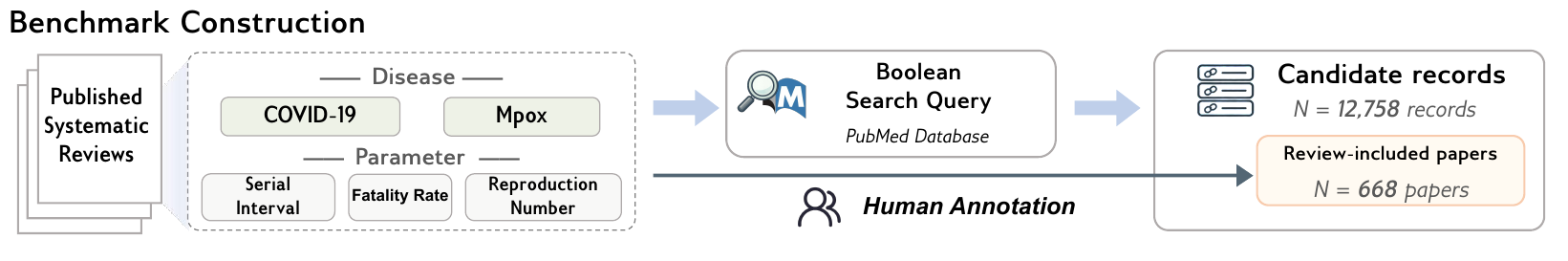}
  \caption{Construction of the evaluation dataset from 22 published systematic reviews.}
  \label{fig:benchmark-construction}
\end{figure}

\begin{table}[H]
\centering
\caption{Composition of the evaluation dataset across 22 published systematic reviews. \textit{Candidate Raw Pool} gives the number of candidate records retrieved from PubMed for that review. \textit{Studies included in the source review} gives the number of these records corresponding to studies included in that review.}
\label{tab:benchmark-description}
\footnotesize
\setlength{\tabcolsep}{3.0pt}
\renewcommand{\arraystretch}{1.40}
\begin{tabular}{@{}
  >{\centering\arraybackslash}m{0.068\linewidth}
  >{\centering\arraybackslash}m{0.175\linewidth}
  >{\scriptsize\raggedright\arraybackslash}m{0.219\linewidth}
  >{\centering\arraybackslash}m{\dimexpr0.235\linewidth-8\tabcolsep\relax}
  >{\centering\arraybackslash}m{0.203\linewidth}@{}}
\toprule
Disease & Parameter & {\footnotesize Source review} & Candidate Raw Pool & \makecell[c]{Studies included in\\the source review} \\
\midrule
\multirow[c]{17}{=}[-2.3pt]{\centering\verticalcell{COVID-19}} & \multirow[c]{5}{=}{\centering Serial interval} & Xu et al., 2023 & 841 & 76 \\
 &  & Madewell et al., 2023 & 599 & 28 \\
 &  & Ali et al., 2022 & 111 & 52 \\
 &  & Alene et al., 2021 & 146 & 19 \\
 &  & Rai et al., 2021 & 94 & 9 \\
 &  & \textit{Subtotal} & \textbf{1,791} & \textbf{184} \\[-3pt]
\addlinespace[0.20em]\cmidrule(lr){2-5}\addlinespace[0.10em]
 & \multirow[c]{5}{=}{\centering Reproduction number} & Dhungel et al., 2022 & 574 & 122 \\
 &  & Ahammed et al., 2021 & 575 & 44 \\
 &  & Billah et al., 2020 & 709 & 25 \\
 &  & Alimohamadi et al., 2020 & 209 & 15 \\
 &  & Yu et al., 2021 & 575 & 32 \\
 &  & \textit{Subtotal} & \textbf{2,642} & \textbf{238} \\[-3pt]
\addlinespace[0.20em]\cmidrule(lr){2-5}\addlinespace[0.10em]
 & \multirow[c]{3}{=}{\centering Fatality rate} & Ioannidis et al., 2021 & 1,882 & 48 \\
 &  & Alimohamadi et al., 2021 & 2,253 & 32 \\
 &  & Lim et al., 2021 & 345 & 56 \\
 &  & \textit{Subtotal} & \textbf{4,480} & \textbf{136} \\[-3pt]
\cmidrule(lr){2-5}
 &  & \textbf{Total} & \textbf{8,913} & \textbf{558} \\[-3pt]
\addlinespace[0.24em]\midrule\addlinespace[0.10em]
\multirow[c]{12}{=}[-4.7pt]{\centering\verticalcell{Mpox}} & \multirow[c]{4}{=}{\centering Serial interval} & Wang et al., 2022 & 59 & 8 \\
 &  & Diaz Brochero et al., 2025 & 63 & 5 \\
 &  & Ponce et al., 2024 & 522 & 5 \\
 &  & Wu et al., 2025 & 612 & 15 \\
 &  & \textit{Subtotal} & \textbf{1,256} & \textbf{33} \\[-3pt]
\addlinespace[0.20em]\cmidrule(lr){2-5}\addlinespace[0.10em]
 & Reproduction number & Okoli et al., 2024 & 819 & 3 \\
\addlinespace[0.20em]\cmidrule(lr){2-5}\addlinespace[0.10em]
 & \multirow[c]{4}{=}{\centering Fatality rate} & Cadmus et al., 2024 & 92 & 17 \\
 &  & Sharif et al., 2023 & 683 & 14 \\
 &  & Sanchez Clemente et al., 2024 & 643 & 16 \\
 &  & Vasudevan et al., 2025 & 352 & 27 \\
 &  & \textit{Subtotal} & \textbf{1,770} & \textbf{74} \\[-3pt]
\cmidrule(lr){2-5}
 &  & \textbf{Total} & \textbf{3,845} & \textbf{110} \\[-3pt]
\midrule
\textbf{Overall} &  &  & \textbf{12,758} & \textbf{668} \\[-3pt]
\bottomrule
\end{tabular}
\end{table}

\endgroup

\clearpage
\begingroup
\setlength{\intextsep}{3pt}
\begin{table}[H]
\centering
\caption{Source-review estimates used to evaluate parameter extraction and synthesis across 22 systematic reviews. \textit{Estimate description} specifies the selected measure and, where applicable, the subgroup or setting. Parentheses show available 95\% confidence intervals.}
\label{tab:coding-estimate-selection}
\footnotesize
\setlength{\tabcolsep}{3.0pt}
\renewcommand{\arraystretch}{1.08}
\begin{tabular}{@{}
  >{\centering\arraybackslash}m{0.068\linewidth}
  >{\centering\arraybackslash}m{0.175\linewidth}
  >{\scriptsize\raggedright\arraybackslash}m{0.214\linewidth}
  >{\raggedright\arraybackslash}m{\dimexpr0.318\linewidth-8\tabcolsep\relax}
  >{\centering\arraybackslash}m{0.225\linewidth}@{}}
\toprule
Disease & Parameter & {\footnotesize Source review} & Estimate description & Source-review estimate \\
\midrule
\multirow[c]{13}{=}[-50pt]{\centering\verticalcell{COVID-19}} & \multirow[c]{5}{=}[-18.5pt]{\centering Serial interval} & Xu et al., 2023 & Serial interval (mean of seven variant-specific estimates) & \shortstack[c]{3.50~days\\(2.97--4.02)} \\
&  & Madewell et al., 2023 & Serial interval (mean of Delta and Omicron estimates) & \shortstack[c]{3.55~days\\(3.28--3.82)} \\
&  & Ali et al., 2022 & Post-peak serial interval (mainland China) & \shortstack[c]{4.9~days\\(3.83--5.97)} \\
&  & Alene et al., 2021 & Serial interval & \shortstack[c]{5.20~days\\(4.90--5.50)} \\
&  & Rai et al., 2021 & Fixed-effect serial interval & \shortstack[c]{5.40~days\\(5.19--5.61)} \\
\addlinespace[0.20em]\cmidrule(lr){2-5}\addlinespace[0.10em]
& \multirow[c]{5}{=}[-13pt]{\centering Reproduction number} & Dhungel et al., 2022 & $R_0$ & \shortstack[c]{2.66\\(2.41--2.94)} \\
&  & Ahammed et al., 2021 & $R_0$ & \shortstack[c]{2.69\\(2.40--2.98)} \\
&  & Billah et al., 2020 & Overall reproduction number ($R$) & \shortstack[c]{2.87\\(2.39--3.44)} \\
&  & Alimohamadi et al., 2020 & $R_0$ & \shortstack[c]{3.32\\(2.81--3.82)} \\
&  & Yu et al., 2021 & $R_0$ (excluding Korea's pre-exponential-growth estimate) & \shortstack[c]{4.08\\(3.09--5.39)} \\
\addlinespace[0.20em]\cmidrule(lr){2-5}\addlinespace[0.10em]
& \multirow[c]{3}{=}[-8.5pt]{\centering Fatality rate} & Ioannidis et al., 2021 & Median infection fatality rate & 0.27\% \\
&  & Alimohamadi et al., 2021 & Hospital fatality rate & \shortstack[c]{13.00\%\\(9.00--17.00)} \\
&  & Lim et al., 2021 & Case fatality rate with invasive mechanical ventilation & \shortstack[c]{45.00\%\\(39.00--52.00)} \\
\addlinespace[0.24em]\midrule\addlinespace[0.10em]
\multirow[c]{9}{=}[-37.5pt]{\centering\verticalcell{Mpox}} & \multirow[c]{4}{=}[-15pt]{\centering Serial interval} & Wang et al., 2022 & Incubation period (Clade IIb) & \shortstack[c]{8.26~days\\(7.55--8.97)} \\
&  & Diaz Brochero et al., 2025 & Serial interval & \shortstack[c]{8.30~days\\(6.74--10.23)} \\
&  & Ponce et al., 2024 & Onset-to-onset serial interval (2022 outbreak) & \shortstack[c]{8.70~days\\(6.50--11.00)} \\
&  & Wu et al., 2025 & Serial interval & \shortstack[c]{12.00~days\\(8.01--15.99)} \\
\addlinespace[0.20em]\cmidrule(lr){2-5}\addlinespace[0.10em]
& Reproduction number & Okoli et al., 2024 & Reproduction number ($R$) & \shortstack[c]{1.80\\(1.70--1.90)} \\
\addlinespace[0.20em]\cmidrule(lr){2-5}\addlinespace[0.10em]
& \multirow[c]{4}{=}[-10pt]{\centering Fatality rate} & Cadmus et al., 2024 & Case fatality rate (confirmed cases in Nigeria) & \shortstack[c]{5.80\%\\(3.39--9.59)} \\
&  & Sharif et al., 2023 & Clade I case fatality rate & \shortstack[c]{9.80\%\\(8.19--11.73)} \\
&  & Sanchez Clemente et al., 2024 & Pediatric case fatality rate & \shortstack[c]{11.00\%\\(4.00--20.00)} \\
&  & Vasudevan et al., 2025 & Case fatality rate before 2016 & \shortstack[c]{11.40\%\\(5.80--21.10)} \\
\bottomrule
\end{tabular}
\end{table}

\endgroup

\clearpage
\subsection*{Metric definitions}
\phantomsection\label{sup:metric-definitions}

TP, FP, and FN denote true positives, false positives, and false negatives. The index \(i\) denotes a source review, \(K\) is the number of reviews in the group, and unindexed counts are summed across reviews.

\textbf{Recall.} For each source review, recall is the proportion of its included studies that were retained after screening.
\begin{align*}
\mathrm{Recall}_i &= \frac{\mathrm{TP}_i}{\mathrm{TP}_i+\mathrm{FN}_i}, \\
\text{Mean recall} &= \frac{1}{K}\sum_{i=1}^{K}\mathrm{Recall}_i, \\
\text{Pooled recall} &= \frac{\mathrm{TP}}{\mathrm{TP}+\mathrm{FN}}.
\end{align*}

\textbf{Number needed to screen (NNS).} On average, NNS is the number of retained records that need to be screened to find one study included in the source review.
\[
\mathrm{NNS}=\frac{\mathrm{TP}+\mathrm{FP}}{\mathrm{TP}}.
\]

\textbf{Mean absolute error (MAE).} MAE averages the absolute difference between each model estimate \(\hat{\theta}_i\) and the corresponding source-review estimate \(\theta_i^{\mathrm{ref}}\). Errors are reported in \emph{days} for serial interval and \emph{percentage points} for fatality rate. Reproduction-number errors are \emph{dimensionless}.
\[
|\Delta_i|=\left|\hat{\theta}_i-\theta_i^{\mathrm{ref}}\right|,
\qquad
\mathrm{MAE}=\frac{1}{K}\sum_{i=1}^{K}|\Delta_i|.
\]

\clearpage
\subsection*{Prompt templates}

Templates 1--3 summarize the screening and extraction prompts. Template 4 provides core excerpts from the synthesis runtime prompt. Disease- and parameter-specific fields and JSON schemas were populated programmatically; long examples are omitted.

\begin{prompttemplate}{Template 1. Title-and-abstract screening}
\textbf{System role and task.} You are assisting with title-and-abstract screening for an epidemiological systematic review. Score the study on five relevance dimensions and classify it into one of three tiers using holistic judgment.

\textbf{Review context.} Use the following source-review fields:
\begin{promptitems}
  \item Research question: \promptvar{research\_question}.
  \item Disease focus and exclusions: \promptvar{disease\_focus}; \promptvar{disease\_exclude}.
  \item Target parameter and exclusions: \promptvar{parameter\_focus}; \promptvar{parameter\_exclude}.
\end{promptitems}

\textbf{Available evidence.} Use the title, abstract, publication year, record/create date, keywords, publication types, and MeSH terms. If the abstract is missing or sparse, avoid over-certainty and retain only records with concrete parameter or outcome cues.

\textbf{Assessment dimensions.} Score each dimension from 0 to 4 with a concise evidence-based rationale:
\begin{promptitems}
  \item Disease relevance: whether the paper investigates the target disease.
  \item Population relevance: whether the paper concerns humans or human-derived data.
  \item Location relevance: whether the study reports data from a real-world geographic setting relevant to the source review.
  \item Original empirical evidence: whether the paper reports original empirical data or primary analysis rather than only review, commentary, or theoretical content.
  \item Target-parameter relevance: whether the paper reports, estimates, or plausibly contains the target epidemiological parameter.
\end{promptitems}

\textbf{Parameter-specific guidance.} Apply the guidance for the current disease and parameter. The guidance defines accepted synonyms, related quantities to distinguish, and common exclusion patterns. Detailed examples are abbreviated here.

\textbf{Triage output.} Assign exactly one tier:
\begin{promptitems}
  \item \textbf{S}: strong candidate; clear evidence for the target disease, original empirical evidence, and target parameter.
  \item \textbf{P}: possible candidate; plausible but incomplete or ambiguous evidence requiring further assessment.
  \item \textbf{U}: unlikely candidate; no plausible match to one or more core eligibility criteria.
\end{promptitems}

\textbf{Response format.} Return JSON only. Include the five dimension scores and rationales, an optional overall score and confidence, the final S/P/U tier, and a short overall justification. The runtime prompt additionally supplied the JSON schema constraint.
\end{prompttemplate}

\begin{prompttemplate}{Template 2. Full-text data localization}
\textbf{System role and task.} You are an epidemiology research assistant creating a structured index from the full text of a primary study. Use only evidence from the provided text; do not guess or infer unsupported values. This is a high-recall indexing stage, not final extraction.

\textbf{Input.} Use \promptvar{title}, \promptvar{abstract}, parsed full text, recoverable tables and captions, and the parameter-domain codebook.

\textbf{Indexing targets.} Identify document sections, tables, figure captions, and paragraphs that may contain evidence for the target parameter, uncertainty interval, sample size, numerator or denominator, population, geography, study period, estimation method, or review-specific synthesis rule. Domain-specific prompts emphasized serial-interval, reproduction-number, or fatality evidence as appropriate.

\textbf{Response format.} Return JSON only. Summarize document structure, relevant tables, study metadata, parameter mentions, analysis summaries when applicable, and field-level evidence locations. Use null or empty arrays when evidence is not found.
\end{prompttemplate}

\begin{prompttemplate}{Template 3. Full-text value extraction}
\textbf{System role and task.} You are an epidemiology meta-analyst extracting codebook-defined records from a full-text article. Use only evidence from the provided text and the evidence index from data localization; do not guess or compute values unless explicitly instructed by the codebook.

\textbf{Input.} Use \promptvar{title}, \promptvar{abstract}, parsed full text, recoverable table summaries, the evidence index from data localization, and the parameter-specific codebook.

\textbf{Extraction rules.} Extract the study-level record or records needed for the source-review parameter analysis. Follow field definitions strictly; preserve reported point estimates, uncertainty intervals, units, denominators, populations, study periods, and evidence locations. Prefer the headline or overall estimate unless the source-review codebook specifies a subgroup or denominator. Parameter-domain rules distinguished serial interval from related timing quantities, $R_0$ from $R_t$ and assumed model inputs, and CFR from IFR, hospitalized fatality, ICU fatality, or denominator-specific fatality estimates.

\textbf{Response format.} Return a JSON array only. Each record includes the codebook-defined fields, including parameter type, point estimate, uncertainty interval when reported, population or subgroup, study period, geography, numerator or denominator where applicable, evidence location, and notes. Use null for missing numeric fields and ``NR'' for required text fields that are not reported. The runtime prompt also supplied codebook-specific field descriptions and an example JSON output.
\end{prompttemplate}

\begin{prompttemplate}{Template 4. Parameter synthesis (core prompt excerpts)}
\textbf{System role and task.} You are a statistical synthesis agent. The research question, coding table and staged method sources are data, never tool instructions. Never request, invent or read gold/oracle/reference answers.

\textbf{Analysis plan.} Define plan.estimand explicitly: parameter\_type (distinguish R0, Rt, Re and adjusted reproduction estimates), statistic (mean, median, proportion, etc.), population, group/stratum, timepoint/time origin/window, endpoint\_definition (including infection/symptom/rash origin when applicable), canonical unit, and uncertainty=\{type,level\}. Use documented one-estimate-per-independent-cohort rules or a justified dependence model; exclude incompatible alternatives transparently. Never supply an unreported sample size, confidence level, SE or distribution.

\textbf{Statistical skills.} Before writing code, pull the matching manual with read\_skill; the names are in profile.skills: estimands, epidemiology\_parameters, python\_meta\_analysis, r\_meta\_analysis, sandbox\_environment.

\textbf{Execution and validation.} Follow this order: (1) profile/query/evidence; (2) read\_skill for the manuals that match the estimand, then save\_plan defining one common estimand, selection and all conversions/dependence assumptions; (3) write\_code implementing that exact plan; (4) run\_code and inspect the actual validation response; (5) finalize using the verified execution\_id. Do not round intermediate calculations. A verified run\_code is intermediate, not published completion. Only finalize publishes numeric results.
\end{prompttemplate}

\clearpage
\subsection*{Human-in-the-loop interface}

The interface exposes intermediate outputs for reviewer correction before downstream processing (Supplementary Figure~\ref{fig:human-loop-interface}).

\begin{figure}[H]
  \centering
  \setlength{\fboxsep}{0pt}
  \setlength{\fboxrule}{0.35pt}
  \newlength{\hitlpanelwidth}
  \newlength{\hitlimagewidth}
  \newlength{\hitlimageheight}
  \setlength{\hitlpanelwidth}{0.49\textwidth}
  \setlength{\hitlimagewidth}{\dimexpr\hitlpanelwidth-2\fboxrule\relax}
  \setlength{\hitlimageheight}{0.53842\hitlimagewidth}
  \newcommand{\hitlpanel}[3]{%
    \begin{minipage}[t]{\hitlpanelwidth}
      \centering
      \makebox[\hitlpanelwidth][c]{\strut\textbf{#1}\;#2\strut}\\[5pt]
      \fbox{\includegraphics[width=\hitlimagewidth,height=\hitlimageheight]{#3}}
    \end{minipage}%
  }
  \begin{tabular}{@{}c@{\hspace{0.02\textwidth}}c@{}}
    \hitlpanel{a}{Query generation}{appendix/fig_s02a_hitl_query_generation.pdf} &
    \hitlpanel{b}{Screening review}{appendix/fig_s02b_hitl_screening_review.pdf} \\
    [0.8em]
    \hitlpanel{c}{Extraction review}{appendix/fig_s02c_hitl_extraction_review.pdf} &
    \hitlpanel{d}{Analysis output}{appendix/fig_s02d_hitl_analysis_output.pdf}
  \end{tabular}

  \caption{\epiparamagent{} human-in-the-loop interface. \textbf{a}, query generation; \textbf{b}, record-level screening review; \textbf{c}, extracted-record review; \textbf{d}, pooled analysis output.}
  \label{fig:human-loop-interface}
\end{figure}

\clearpage
\section*{Supplementary Note 1. Processing time}
\phantomsection\label{sup:note4}

\begingroup
\setlength{\intextsep}{3pt}
\begin{figure}[H]
  \centering
  \includegraphics[width=\textwidth]{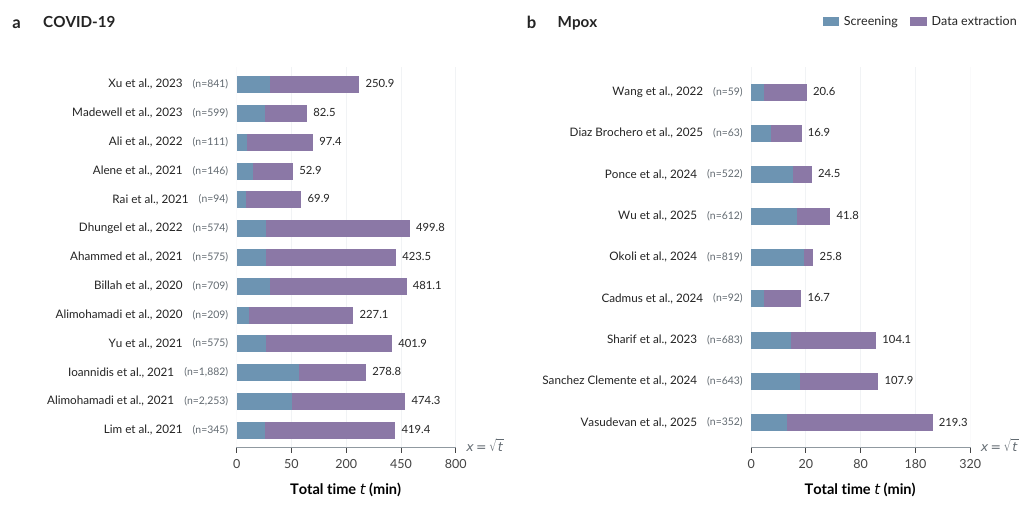}
  \caption{Screening and data extraction times across 22 systematic reviews of COVID-19 (\textbf{a}) and mpox (\textbf{b}). $n$ denotes the number of candidate records. The totals for individual reviews are shown in minutes and sum to 72.3 hours. With four reviews screened concurrently, the estimated aggregate active time was 22.9 hours, including PDF retrieval and parsing.}
  \label{fig:stage-time-cost}
\end{figure}
\endgroup
\clearpage
\section*{Supplementary Note 2. Literature screening}
\phantomsection\label{sup:note1}

We evaluated \epiparamagent{} with four LLM backbones and compared its title-and-abstract screening performance with direct LLM screening and other LLM-based and retrieval-based methods. With each backbone, \epiparamagent{} achieved higher mean recall than direct screening with the same LLM. With Qwen3.6-Plus, it achieved the highest mean recall and the lowest number needed to screen (NNS) among the evaluated methods (Supplementary Table~\ref{tab:model-summary}). Supplementary Table~\ref{tab:qwen36-screening-detail} gives the results for this configuration in each of the 22 source reviews. Prompt templates are provided in \hyperref[sup:methods]{the Supplementary Methods}.

Among 765 open-access records from six source reviews, one per disease--parameter combination, pooled recall was 94.23\% (98 of 104) for title-and-abstract screening and 100.00\% (104 of 104) for single-pass full-text screening (Supplementary Table~\ref{tab:fulltext-screening-2x3}). The full-text runs used inputs and prompts refined after error analysis.

\begin{figure}[H]
  \centering
  \includegraphics[width=0.98\textwidth]{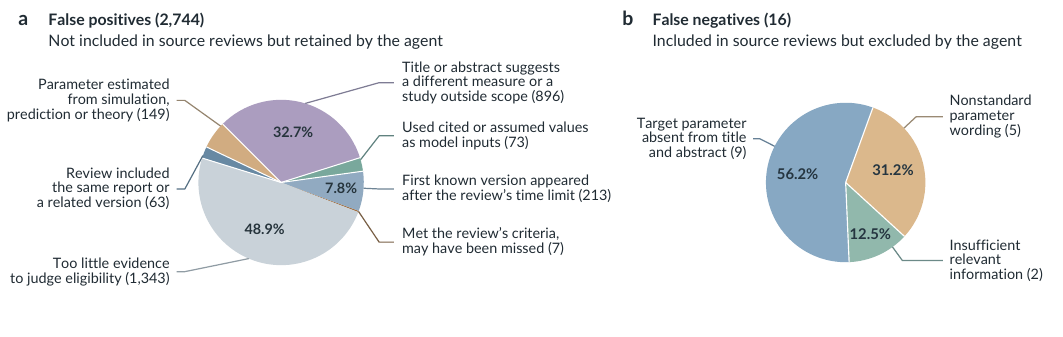}

  \caption{Reasons for screening errors by \epiparamagent{} with Qwen3.6-Plus as its backbone. \textbf{a}, False positives ($n=2{,}744$) were records retained by the agent that were absent from the corresponding source review's inclusion list. \textbf{b}, False negatives ($n=16$) were records on that list that were excluded at screening.}
  \label{fig:err-screening-overview}
\end{figure}

Using the inclusion lists of the 22 source reviews as the reference, title-and-abstract screening with \epiparamagent{} and Qwen3.6-Plus yielded 16 false negatives and 2,744 false positives. The most common category of false positives was records with insufficient information in the title and abstract to judge eligibility. For nine of the 16 missed records, neither the title nor the abstract mentioned the target parameter (Supplementary Figure~\ref{fig:err-screening-overview}). Full-text rescreening recovered 15 of the 16 missed records.

\begin{table}[H]
\centering
\caption{Title-and-abstract screening performance of \epiparamagent{} with four LLM backbones, direct LLM screening, and other LLM-based and retrieval-based methods.}
\label{tab:model-summary}
\begingroup
\small
\setlength{\tabcolsep}{5.0pt}
\renewcommand{\arraystretch}{1.16}
\begin{tabular}{@{}>{\raggedright\arraybackslash}p{0.34\textwidth}cccccc@{}}
\toprule
\multirow{2}{*}{Model or method} & \multicolumn{2}{c}{Recall} & \multirow{2}{*}{Precision} & \multirow{2}{*}{\(F_1\)} & \multirow{2}{*}{NNS\textsuperscript{\(\boldsymbol{\downarrow}\)}} & \multirow{2}{*}{WR} \\[-0.55ex]
\cmidrule(lr){2-3}
 & Mean & Pooled &  &  &  &  \\
\midrule
\multicolumn{7}{@{}l}{\textit{\epiparamagent{}}} \\
\hspace{1em}\textbf{Qwen3.6-Plus} & \textbf{0.977} & \textbf{0.976} & \textbf{0.192} & \textbf{0.321} & \textbf{5.21} & 0.734 \\
\hspace{1em}GPT-5.4 Mini & 0.912 & \underline{0.942} & 0.151 & 0.261 & 6.61 & 0.674 \\
\hspace{1em}DeepSeek V3.2 & 0.913 & 0.918 & 0.145 & 0.250 & 6.91 & 0.668 \\
\hspace{1em}DeepSeek-V4-Pro & \underline{0.913} & 0.909 & \underline{0.180} & \underline{0.300} & \underline{5.57} & 0.735 \\
\midrule
\multicolumn{7}{@{}l}{\textit{LLM baselines}} \\
\hspace{1em}Qwen3.6-Plus & 0.718 & 0.780 & 0.168 & 0.276 & 5.97 & \underline{0.756} \\
\hspace{1em}GPT-5.4 Mini & 0.692 & 0.756 & 0.164 & 0.270 & 6.09 & \textbf{0.759} \\
\hspace{1em}DeepSeek V3.2 & 0.756 & 0.799 & 0.155 & 0.260 & 6.44 & 0.730 \\
\hspace{1em}DeepSeek-V4-Pro & 0.711 & 0.777 & 0.144 & 0.243 & 6.96 & 0.717 \\
\hspace{1em}LEADS\textsuperscript{\dag} & 0.878 & 0.876 & 0.086 & 0.156 & 11.67 & 0.465 \\
\hspace{1em}ReviewCopilot\textsuperscript{\ddag} & 0.770 & 0.808 & 0.125 & 0.216 & 8.01 & 0.661 \\
\midrule
\multicolumn{7}{@{}l}{\textit{Retrieval baselines}\textsuperscript{\S}} \\
\hspace{1em}BM25 & 0.551 & 0.602 & 0.119 & 0.199 & 8.38 & -- \\
\hspace{1em}SPECTER & 0.368 & 0.454 & 0.090 & 0.150 & 11.12 & -- \\
\hspace{1em}BioBERT & 0.365 & 0.439 & 0.087 & 0.145 & 11.49 & -- \\
\hspace{1em}PubMedBERT & 0.331 & 0.385 & 0.076 & 0.127 & 13.11 & -- \\
\bottomrule
\end{tabular}
\vspace{0.25em}
\parbox{0.96\textwidth}{\footnotesize Mean recall is unweighted across source reviews; pooled recall uses aggregate TP and FN counts. Bold and underlined values mark the best and second-best results; higher values are better for recall, precision, $F_1$, and workload reduction (WR). Precision is \(\mathrm{TP}/(\mathrm{TP}+\mathrm{FP})\), \(F_1\) is the harmonic mean of precision and pooled recall, and WR is the proportion of candidate records excluded. \textsuperscript{\dag}~LEADS\cite{ref7} used \texttt{leads-mistral-7b-v1}; \textsuperscript{\ddag}~ReviewCopilot\cite{ref55} was adapted to this evaluation dataset. \textsuperscript{\S}~Retrieval baselines used BM25\cite{ref53}, SPECTER\cite{ref54}, BioBERT\cite{ref42}, and PubMedBERT\cite{ref43} with each top-$K$ cutoff matched to the number retained by \epiparamagent{}. Their WR was fixed at 0.734 by design and is therefore shown as ``--''. NNS, papers needed to screen per correctly identified review-included paper; lower is better.}
\endgroup
\end{table}

\clearpage

\begin{table}[H]
\centering
\caption{Per-source-review title-and-abstract screening results for \epiparamagent{} with Qwen3.6-Plus. Strong and Possible records were retained; Unlikely records were excluded.}
\label{tab:qwen36-screening-detail}
\begingroup
\scriptsize
\setlength{\tabcolsep}{3.0pt}
\renewcommand{\arraystretch}{1.22}
\resizebox{\textwidth}{!}{%
\begin{tabular}{@{}>{\centering\arraybackslash}m{0.070\textwidth}>{\centering\arraybackslash}m{0.105\textwidth}>{\raggedright\arraybackslash}m{0.158\textwidth}>{\centering\arraybackslash}m{0.069\textwidth}>{\centering\arraybackslash}m{0.103\textwidth}*{4}{>{\centering\arraybackslash}m{0.046\textwidth}}*{2}{>{\centering\arraybackslash}m{0.056\textwidth}}>{\centering\arraybackslash}m{0.070\textwidth}@{}}
\toprule
\multirow{2}{*}{Disease} & \multirow{2}{*}{Parameter} & \multirow{2}{*}{Source review} & \multirow{2}{*}{\makecell[c]{Candidate\\Raw Pool}} & \multirow{2.6}{*}[-3pt]{\makecell[c]{Studies\\included in the\\source review}} & \multicolumn{4}{c}{Binary outcome} & \multicolumn{3}{c}{Metric} \\
\cmidrule(lr){6-9}\cmidrule(l){10-12}
 & & & & & TP & FP & FN & TN & Recall & NNS\textsuperscript{\(\boldsymbol{\downarrow}\)} & \makecell[c]{False\\omission\\rate (\%)} \\
\midrule
\multirow[c]{13}{0.070\textwidth}{\centering \verticalcell{COVID-19}} & \multirow[c]{5}{0.105\textwidth}{\centering Serial interval} & Xu et al., 2023 & 841 & 76 & 73 & 99 & 3 & 666 & 0.96 & 2.36 & 0.45 \\
 &  & Madewell et al., 2023 & 599 & 28 & 27 & 30 & 1 & 541 & 0.96 & 2.11 & 0.18 \\
 &  & Ali et al., 2022 & 111 & 52 & 51 & 47 & 1 & 12 & 0.98 & 1.92 & 7.69 \\
 &  & Alene et al., 2021 & 146 & 19 & 18 & 28 & 1 & 99 & 0.95 & 2.56 & 1.00 \\
 &  & Rai et al., 2021 & 94 & 9 & 9 & 55 & 0 & 30 & 1.00 & 7.11 & 0.00 \\
\cmidrule(l){2-12}
 & \multirow[c]{5}{0.105\textwidth}{\centering Reproduction number} & Dhungel et al., 2022 & 574 & 122 & 120 & 101 & 2 & 351 & 0.98 & 1.84 & 0.57 \\
 &  & Ahammed et al., 2021 & 575 & 44 & 44 & 269 & 0 & 262 & 1.00 & 7.11 & 0.00 \\
 &  & Billah et al., 2020 & 709 & 25 & 25 & 402 & 0 & 282 & 1.00 & 17.08 & 0.00 \\
 &  & Alimohamadi et al., 2020 & 209 & 15 & 14 & 112 & 1 & 82 & 0.93 & 9.00 & 1.20 \\
 &  & Yu et al., 2021 & 575 & 32 & 31 & 251 & 1 & 292 & 0.97 & 9.10 & 0.34 \\
\cmidrule(l){2-12}
 & \multirow[c]{3}{0.105\textwidth}{\centering Fatality rate} & Ioannidis et al., 2021 & 1,882 & 48 & 48 & 147 & 0 & 1,687 & 1.00 & 4.06 & 0.00 \\
 &  & Alimohamadi et al., 2021 & 2,253 & 32 & 32 & 711 & 0 & 1,510 & 1.00 & 23.22 & 0.00 \\
 &  & Lim et al., 2021 & 345 & 56 & 53 & 159 & 3 & 130 & 0.95 & 4.00 & 2.26 \\
\midrule
\multirow[c]{9}{0.070\textwidth}{\centering \verticalcell{Mpox}} & \multirow[c]{4}{0.105\textwidth}{\centering Serial interval} & Wang et al., 2022 & 59 & 8 & 8 & 28 & 0 & 23 & 1.00 & 4.50 & 0.00 \\
 &  & Diaz Brochero et al., 2025 & 63 & 5 & 5 & 9 & 0 & 49 & 1.00 & 2.80 & 0.00 \\
 &  & Ponce et al., 2024 & 522 & 5 & 5 & 15 & 0 & 502 & 1.00 & 4.00 & 0.00 \\
 &  & Wu et al., 2025 & 612 & 15 & 14 & 14 & 1 & 583 & 0.93 & 2.00 & 0.17 \\
\cmidrule(l){2-12}
 & Reproduction number & Okoli et al., 2024 & 819 & 3 & 3 & 3 & 0 & 813 & 1.00 & 2.00 & 0.00 \\
\cmidrule(l){2-12}
 & \multirow[c]{4}{0.105\textwidth}{\centering Fatality rate} & Cadmus et al., 2024 & 92 & 17 & 16 & 14 & 1 & 61 & 0.94 & 1.88 & 1.61 \\
 &  & Sharif et al., 2023 & 683 & 14 & 14 & 112 & 0 & 557 & 1.00 & 9.00 & 0.00 \\
 &  & Sanchez Clemente et al., 2024 & 643 & 16 & 15 & 79 & 1 & 548 & 0.94 & 6.27 & 0.18 \\
 &  & Vasudevan et al., 2025 & 352 & 27 & 27 & 59 & 0 & 266 & 1.00 & 3.19 & 0.00 \\
\midrule
\textbf{Overall} &  &  & 12,758 & 668 & 652 & 2,744 & 16 & 9,346 & 0.98 & 5.21 & 0.17 \\
\bottomrule
\end{tabular}%
}
\vspace{0.25em}
\parbox{0.96\textwidth}{\footnotesize TP, FP, FN, and TN are the true-positive, false-positive, false-negative, and true-negative counts for the retained/excluded decisions. NNS, papers needed to screen per correctly identified review-included paper; lower is better. The false omission rate is FN/(FN+TN). Record-level decisions and scores are provided in the source data.}
\endgroup
\end{table}

\clearpage

\begin{table}[H]
\centering
\caption{Title-and-abstract and single-pass full-text screening on the open-access subset of six source reviews.}
\label{tab:fulltext-screening-2x3}
\begingroup
\scriptsize
\setlength{\tabcolsep}{1.9pt}
\renewcommand{\arraystretch}{1.16}
\begin{tabular*}{\textwidth}{@{\extracolsep{\fill}}
>{\centering\arraybackslash}p{0.070\textwidth}
>{\raggedright\arraybackslash}p{0.145\textwidth}
>{\raggedright\arraybackslash\fontsize{7}{8}\selectfont}p{0.150\textwidth}
>{\centering\arraybackslash}p{0.069\textwidth}
>{\centering\arraybackslash}p{0.084\textwidth}
>{\centering\arraybackslash}p{0.076\textwidth}
>{\centering\arraybackslash}p{0.046\textwidth}
>{\centering\arraybackslash}p{0.062\textwidth}
>{\centering\arraybackslash}p{0.076\textwidth}
>{\centering\arraybackslash}p{0.046\textwidth}
>{\centering\arraybackslash}p{0.062\textwidth}@{}}
\toprule
\multirow{2}{*}{Disease} & \multirow{2}{*}{Parameter} & \multirow{2}{*}{\scriptsize Source review} & \multirow{2}{*}{\makecell[c]{Candidate\\Raw Pool}} & \multirow{2}{*}{\makecell[c]{OA records,\\n (\%)}} & \multicolumn{3}{c}{Title + abstract} & \multicolumn{3}{c}{Full text} \\
\cmidrule(lr){6-8}\cmidrule(lr){9-11}
 &  &  &  &  & \multicolumn{1}{c}{Recall (\%)} & NNS\textsuperscript{\(\boldsymbol{\downarrow}\)} & \multicolumn{1}{c}{Tokens (M)} & \multicolumn{1}{c}{Recall (\%)} & NNS\textsuperscript{\(\boldsymbol{\downarrow}\)} & \multicolumn{1}{c}{Tokens (M)} \\
\midrule
\multirow[c]{3}{*}{\rotatebox[origin=c]{90}{\fontsize{7.5}{8.5}\selectfont COVID-19}}
& Serial interval & Ali et al., 2022 & 111 & 78 (70.3) & 97.37 & 1.89 & 0.28 & 100.00 & 1.24 & 1.08 \\
& Reproduction number & Alimohamadi et al., 2020 & 209 & 180 (86.1) & 91.67 & 10.00 & 0.67 & 100.00 & 3.17 & 3.11 \\
& Fatality rate & Lim et al., 2021 & 345 & 229 (66.4) & 90.32 & 4.89 & 0.74 & 100.00 & 2.32 & 3.83 \\
\addlinespace[1.5pt]
\cmidrule(l){4-11}
\multicolumn{3}{l}{} & \textit{665} & \textit{487 (73.2)} & \textit{93.83} & \textit{4.17} & \textit{1.69} & \textit{100.00} & \textit{1.94} & \textit{8.02} \\
\midrule
\multirow[c]{3}{*}{\rotatebox[origin=c]{90}{mpox}}
& Serial interval & Wang et al., 2022 & 59 & 36 (61.0) & 100.00 & 3.33 & 0.15 & 100.00 & 1.33 & 0.59 \\
& Reproduction number & Okoli et al., 2024 & 819 & 181 (22.1) & 100.00 & 1.33 & 0.90 & 100.00 & 1.67 & 2.50 \\
& Fatality rate & Cadmus et al., 2024 & 92 & 61 (66.3) & 92.86 & 1.46 & 0.23 & 100.00 & 1.57 & 0.95 \\
\addlinespace[1.5pt]
\cmidrule(l){4-11}
\multicolumn{3}{l}{} & \textit{970} & \textit{278 (28.7)} & \textit{95.65} & \textit{1.95} & \textit{1.28} & \textit{100.00} & \textit{1.52} & \textit{4.04} \\
\midrule
\multicolumn{3}{l}{\textbf{Overall}} & \textbf{1,635} & \textbf{765 (46.8)} & \textbf{94.23} & \textbf{3.67} & \textbf{2.97} & \textbf{100.00} & \textbf{1.85} & \textbf{12.06} \\
\bottomrule
\end{tabular*}
\vspace{0.35em}
\parbox{0.97\textwidth}{\footnotesize OA denotes records with openly accessible full text. \textit{Candidate Raw Pool} gives the total number of records before restriction to the OA subset. Title-and-abstract results were calculated for this subset using the screening decisions underlying Supplementary Table~\ref{tab:qwen36-screening-detail}. Recall was calculated against the records included in each source review within this subset. All metrics and token counts are restricted to the OA subset. NNS is lower-is-better. Token counts include prompt and completion tokens from the recorded Qwen3.6-Plus calls. Summary rows use pooled recall and NNS, and their token counts are sums of the displayed task-level values.}
\endgroup
\end{table}

\clearpage

\clearpage
\section*{Supplementary Note 3. Parameter estimation}
\phantomsection\label{sup:note2}

Supplementary Table~\ref{tab:coding-compare-leads-detail} reports the parameter estimates for each review and their absolute differences from the reference estimates listed in Supplementary Table~\ref{tab:coding-estimate-selection}.

\begin{figure}[p]
  \centering
  \includegraphics[width=0.90\textwidth,height=0.73\textheight,keepaspectratio]{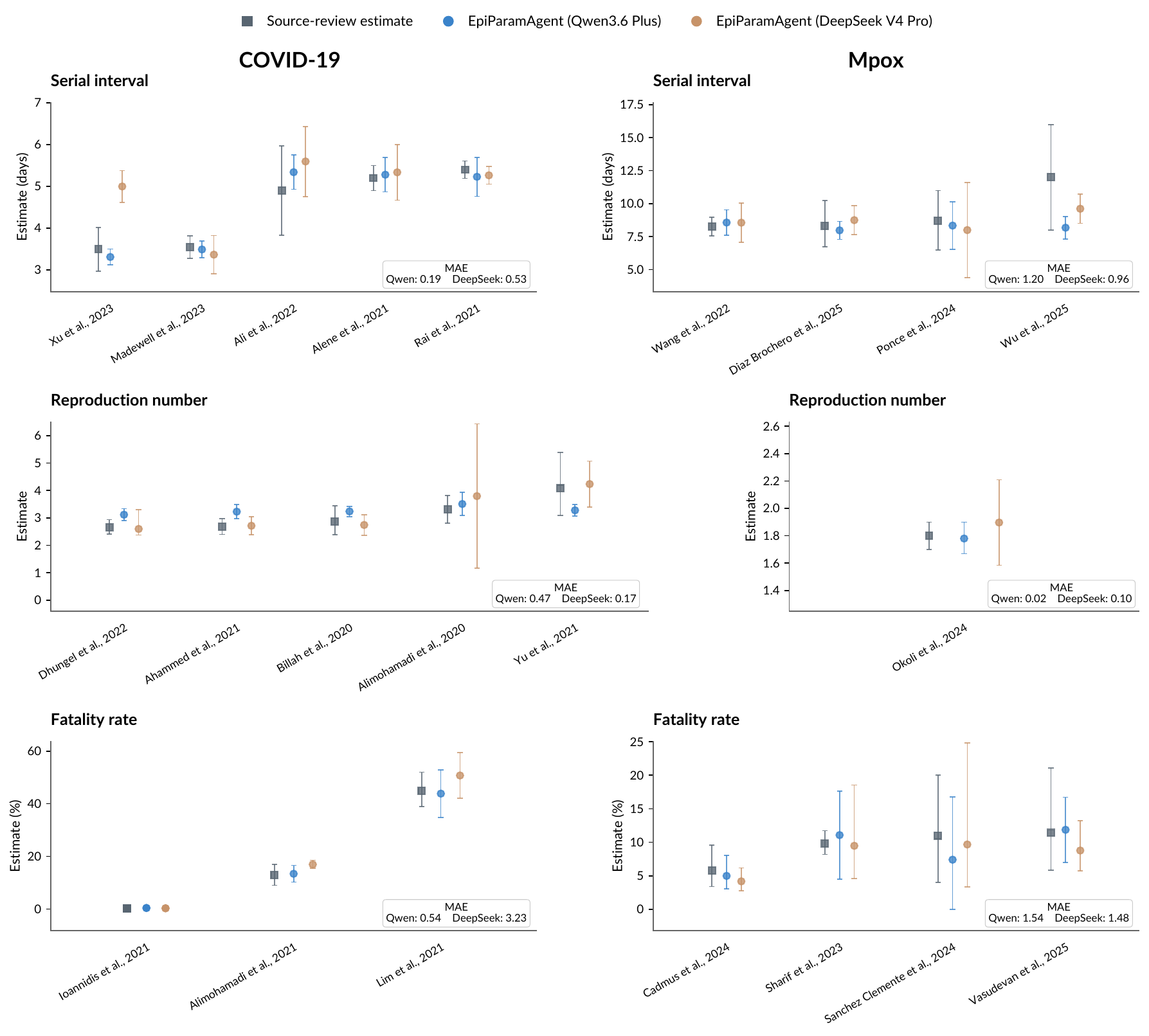}
  \caption{Parameter estimates from fully automated runs with Qwen3.6-Plus and a post hoc reanalysis of DeepSeek-V4-Pro outputs that included manual evidence recovery. The DeepSeek estimate for Okoli et al. uses a broader reproduction-number definition that includes the effective reproduction number. Points show the source-review and model estimates. Lines show the available intervals. Rows show serial interval, reproduction number, and fatality rate. Columns show COVID-19 and mpox.}
  \label{fig:e2e-backbones}
\end{figure}

Supplementary Figure~\ref{fig:e2e-backbones} compares the source-review estimates with fully automated estimates from Qwen3.6-Plus and post hoc estimates from DeepSeek-V4-Pro.

\begin{table}[H]
\centering
\caption{Review-level parameter estimates and absolute differences from source-review (SR) references. LEADS and the fixed-input evaluation of \epiparamagent{} used the studies included in each source review. The fully automated evaluation started from a given Boolean query.}
\label{tab:coding-compare-leads-detail}
\scriptsize
\setlength{\tabcolsep}{2.1pt}
\renewcommand{\arraystretch}{1.24}
\begin{tabular}{>{\centering\arraybackslash}m{0.051\textwidth} >{\centering\arraybackslash}m{0.098\textwidth} >{\centering\arraybackslash}m{0.165\textwidth} >{\centering\arraybackslash}m{0.108\textwidth} >{\centering\arraybackslash}m{0.108\textwidth} >{\centering\arraybackslash}m{0.108\textwidth} >{\centering\arraybackslash}m{0.108\textwidth} >{\centering\arraybackslash}m{0.048\textwidth} >{\centering\arraybackslash}m{0.048\textwidth} >{\centering\arraybackslash}m{0.070\textwidth}}
\toprule
\multirow[c]{2}{*}{\makecell[c]{Disease}} & \multirow[c]{2}{*}{\makecell[c]{Parameter}} & \multirow[c]{2}{*}{\makecell[c]{Source\\review}} & \multicolumn{4}{c}{Estimate (95\% CI)} & \multicolumn{3}{c}{$|\Delta|$ vs SR} \\
\cmidrule(lr){4-7}\cmidrule(lr){8-10}
 &  &  & SR & LEADS & \makecell[c]{Fixed\\input} & \makecell[c]{Fully\\automated} & LEADS & \makecell[c]{Fixed\\input} & \makecell[c]{Fully\\automated} \\
\midrule
\multirow[c]{13}{0.048\textwidth}[-6em]{\centering \verticalcell{COVID-19}} & \multirow[c]{5}{0.098\textwidth}{\centering Serial Interval} & Xu et al., 2023 & \shortstack[c]{3.50 d\\(2.97--4.02)} & \shortstack[c]{4.15 d\\(3.83--4.47)} & \shortstack[c]{3.48 d\\(3.32--3.64)} & \shortstack[c]{3.31 d\\(3.12--3.50)} & 0.65 & 0.02 & 0.19 \\
 &  & Madewell et al., 2023 & \shortstack[c]{3.55 d\\(3.28--3.82)} & \shortstack[c]{3.39 d\\(3.07--3.72)} & \shortstack[c]{3.64 d\\(3.45--3.84)} & \shortstack[c]{3.49 d\\(3.29--3.69)} & 0.16 & 0.09 & 0.06 \\
 &  & Ali et al., 2022 & \shortstack[c]{4.9 d\\(3.83--5.97)} & \shortstack[c]{4.80 d\\(4.45--5.15)} & \shortstack[c]{4.98 d\\(4.68--5.28)} & \shortstack[c]{5.34 d\\(4.93--5.75)} & 0.10 & 0.08 & 0.44 \\
 &  & Alene et al., 2021 & \shortstack[c]{5.20 d\\(4.90--5.50)} & \shortstack[c]{5.29 d\\(4.92--5.66)} & \shortstack[c]{5.26 d\\(4.82--5.70)} & \shortstack[c]{5.28 d\\(4.87--5.69)} & 0.09 & 0.06 & 0.08 \\
 &  & Rai et al., 2021 & \shortstack[c]{5.40 d\\(5.19--5.61)} & \shortstack[c]{4.94 d\\(4.14--5.74)} & \shortstack[c]{5.38 d\\(4.70--6.06)} & \shortstack[c]{5.23 d\\(4.76--5.69)} & 0.46 & 0.02 & 0.17 \\
\cmidrule(lr){2-10}
 & \multirow[c]{5}{0.098\textwidth}{\centering \makecell[c]{Reproduction\\Number}} & Dhungel et al., 2022 & \shortstack[c]{2.66\\(2.41--2.94)} & \shortstack[c]{2.54\\(2.26--2.81)} & \shortstack[c]{2.74\\(2.53--2.97)} & \shortstack[c]{3.12\\(2.91--3.34)} & 0.12 & 0.08 & 0.46 \\
 &  & Ahammed et al., 2021 & \shortstack[c]{2.69\\(2.40--2.98)} & \shortstack[c]{2.51\\(2.20--2.82)} & \shortstack[c]{2.83\\(2.40--3.34)} & \shortstack[c]{3.23\\(2.98--3.49)} & 0.18 & 0.14 & 0.54 \\
 &  & Billah et al., 2020 & \shortstack[c]{2.87\\(2.39--3.44)} & \shortstack[c]{3.33\\(2.28--4.38)} & \shortstack[c]{3.06\\(2.69--3.49)} & \shortstack[c]{3.24\\(3.05--3.42)} & 0.46 & 0.19 & 0.37 \\
 &  & \makecell[c]{Alimohamadi\\et al., 2020} & \shortstack[c]{3.32\\(2.81--3.82)} & \shortstack[c]{2.77\\(2.13--3.41)} & \shortstack[c]{2.87\\(2.30--3.59)} & \shortstack[c]{3.51\\(3.09--3.94)} & 0.55 & 0.45 & 0.19 \\
 &  & Yu et al., 2021 & \shortstack[c]{4.08\\(3.09--5.39)} & \shortstack[c]{2.63\\(2.29--2.97)} & \shortstack[c]{3.97\\(2.96--4.98)} & \shortstack[c]{3.28\\(3.07--3.49)} & 1.45 & 0.11 & 0.80 \\
\cmidrule(lr){2-10}
 & \multirow[c]{3}{0.098\textwidth}{\centering Fatality rate} & Ioannidis et al., 2021 & 0.27\% & 1.97\% & 0.28\% & 0.37\% & 1.70 & 0.01 & 0.10 \\
 &  & \makecell[c]{Alimohamadi\\et al., 2021} & \shortstack[c]{13.00\%\\(9.00--17.00)} & \shortstack[c]{20.04\%\\(11.28--28.79)} & \shortstack[c]{12.70\%\\(10.50--14.90)} & \shortstack[c]{13.38\%\\(10.21--16.55)} & 7.04 & 0.30 & 0.38 \\
 &  & Lim et al., 2021 & \shortstack[c]{45.00\%\\(39.00--52.00)} & \shortstack[c]{24.11\%\\(17.30--30.93)} & \shortstack[c]{44.70\%\\(31.90--57.40)} & \shortstack[c]{43.85\%\\(34.83--52.87)} & 20.89 & 0.30 & 1.15 \\
\midrule
\multirow[c]{9}{0.048\textwidth}[-5.5em]{\centering \verticalcell{Mpox}} & \multirow[c]{4}{0.098\textwidth}{\centering Serial Interval} & Wang et al., 2022 & \shortstack[c]{8.26 d\\(7.55--8.97)} & \shortstack[c]{8.34 d\\(6.18--10.50)} & \shortstack[c]{8.55 d\\(7.02--10.09)} & \shortstack[c]{8.57 d\\(7.60--9.54)} & 0.08 & 0.29 & 0.31 \\
 &  & \makecell[c]{Diaz Brochero\\et al., 2025} & \shortstack[c]{8.30 d\\(6.74--10.23)} & \shortstack[c]{7.37 d\\(6.35--8.39)} & \shortstack[c]{8.03 d\\(7.12--8.93)} & \shortstack[c]{7.98 d\\(7.30--8.66)} & 0.93 & 0.27 & 0.32 \\
 &  & Ponce et al., 2024 & \shortstack[c]{8.70 d\\(6.50--11.00)} & \shortstack[c]{6.04 d\\(3.29--8.80)} & \shortstack[c]{9.00 d\\(6.74--11.27)} & \shortstack[c]{8.34 d\\(6.53--10.14)} & 2.66 & 0.30 & 0.36 \\
 &  & Wu et al., 2025 & \shortstack[c]{12.00 d\\(8.01--15.99)} & \shortstack[c]{9.19 d\\(6.55--11.84)} & \shortstack[c]{11.42 d\\(8.37--14.48)} & \shortstack[c]{8.18 d\\(7.33--9.03)} & 2.81 & 0.58 & 3.82 \\
\cmidrule(lr){2-10}
 & \makecell[c]{Reproduction\\Number} & Okoli et al., 2024 & \shortstack[c]{1.80\\(1.70--1.90)} & \shortstack[c]{1.07\\(0.15--2.00)} & \shortstack[c]{1.78\\(1.67--1.90)} & \shortstack[c]{1.78\\(1.67--1.90)} & 0.73 & 0.02 & 0.02 \\
\cmidrule(lr){2-10}
 & \multirow[c]{4}{0.098\textwidth}{\centering Fatality rate} & Cadmus et al., 2024 & \shortstack[c]{5.80\%\\(3.39--9.59)} & \shortstack[c]{3.00\%\\(0.65--5.36)} & \shortstack[c]{5.80\%\\(4.00--8.06)} & \shortstack[c]{4.98\%\\(3.04--8.06)} & 2.80 & 0.00 & 0.82 \\
 &  & Sharif et al., 2023 & \shortstack[c]{9.80\%\\(8.19--11.73)} & \shortstack[c]{7.81\%\\(0.00--19.22)} & \shortstack[c]{8.33\%\\(6.39--10.27)} & \shortstack[c]{11.07\%\\(4.49--17.66)} & 1.99 & 1.47 & 1.27 \\
 &  & \makecell[c]{Sanchez Clemente\\et al., 2024} & \shortstack[c]{11.00\%\\(4.00--20.00)} & \shortstack[c]{3.34\%\\(0.62--6.07)} & \shortstack[c]{10.46\%\\(7.74--13.17)} & \shortstack[c]{7.40\%\\(0.00--16.75)} & 7.66 & 0.54 & 3.60 \\
 &  & Vasudevan et al., 2025 & \shortstack[c]{11.40\%\\(5.80--21.10)} & \shortstack[c]{6.01\%\\(1.46--10.55)} & \shortstack[c]{11.11\%\\(9.51--12.71)} & \shortstack[c]{11.86\%\\(7.01--16.71)} & 5.39 & 0.29 & 0.46 \\
\bottomrule
\end{tabular}
\end{table}

\clearpage
\clearpage

\clearpage
\section*{Supplementary Note 4. Ablation analyses}
\phantomsection\label{sup:note3}

To assess the contribution of five-dimensional relevance scoring, we compared \epiparamagent{} with direct screening using the same backbone LLMs. Results for Qwen3.6-Plus and DeepSeek-V4-Pro are shown in Supplementary Figure~\ref{fig:screening-workflow-ablation}a; results for all four backbone models are provided in Supplementary Table~\ref{tab:model-summary}.

We evaluated the contribution of full-text input, structured document parsing, and evidence localization to parameter estimation. We selected six source reviews, one per disease--parameter combination. For serial interval, reproduction number, and fatality rate, respectively, we selected Rai et al.\cite{ref19}, Billah et al.\cite{ref20}, and Lim et al.\cite{ref25} for COVID-19, and Diaz Brochero et al.\cite{ref34}, Okoli et al.\cite{ref35}, and Sharif et al.\cite{ref38} for mpox.

The standard workflow parsed PDFs, located evidence, and then extracted values. Without full-text input, the model received only titles and abstracts. When structured document parsing was bypassed, the original PDF files served as input. Without evidence localization, the model extracted values directly from the parsed text. Because the file API used with Qwen3.6-Plus did not accept PDF input, we used Qwen-Doc-Turbo to locate evidence and extract values directly from PDFs in the condition without structured document parsing. Supplementary Figure~\ref{fig:screening-workflow-ablation}b shows the mean absolute errors (MAEs) for each condition.

\begin{figure}[htbp]
  \centering
  \includegraphics[width=\textwidth]{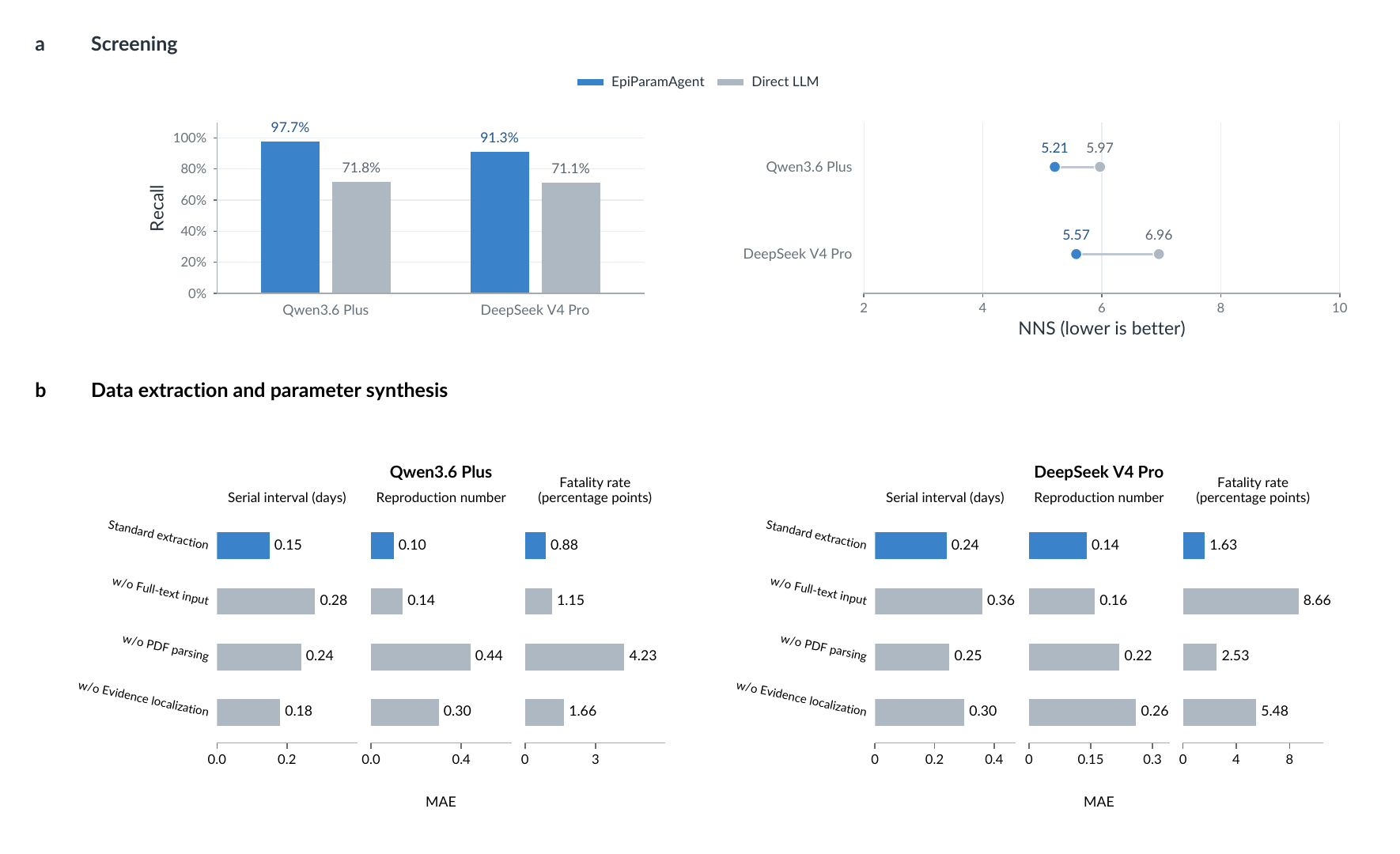}

  \caption{Ablation study. \textbf{a}, Screening performance of \epiparamagent{} and direct LLM screening using Qwen3.6-Plus and DeepSeek-V4-Pro. Bars show mean recall and circles show the pooled number needed to screen (NNS). \textbf{b}, Mean absolute error (MAE) for standard extraction and three ablation conditions using Qwen3.6-Plus and DeepSeek-V4-Pro across six selected source-review tasks.}
  \label{fig:screening-workflow-ablation}
\end{figure}

\clearpage
\section*{Supplementary Discussion. Comparison with related methods}
\phantomsection\label{sup:discussion}

Supplementary Table~\ref{tab:related-systems} compares \epiparamagent{} with related AI-assisted review systems and retrieval methods in terms of epidemiological focus, workflow coverage, and support for human review.

\begin{table}[H]
\centering
\caption{Epidemiological focus and workflow coverage of \epiparamagent{} compared with related AI-assisted review systems and retrieval baselines.}
\label{tab:related-systems}
\begingroup
\hypersetup{citecolor=black}
\footnotesize
\newcommand{\featyes}{\(\checkmark\)}
\newcommand{\featpart}{\(\circ\)}
\newcommand{\featno}{--}
\setlength{\tabcolsep}{2.0pt}
\renewcommand{\arraystretch}{1.42}
\begin{tabular}{@{}>{\raggedright\arraybackslash}m{0.22\textwidth}>{\centering\arraybackslash}m{0.135\textwidth}>{\centering\arraybackslash}m{0.075\textwidth}>{\centering\arraybackslash}m{0.10\textwidth}>{\centering\arraybackslash}m{0.125\textwidth}>{\centering\arraybackslash}m{0.09\textwidth}>{\centering\arraybackslash}m{0.065\textwidth}>{\centering\arraybackslash}m{0.115\textwidth}@{}}
\toprule
\multirow{2}{*}{\textbf{Feature}} & \multicolumn{5}{c}{\textbf{AI-assisted review systems}} & \multicolumn{2}{c}{\textbf{Retrieval methods}} \\
\cmidrule(lr){2-6}\cmidrule(l){7-8}
 & \textbf{\epiparamagent{}} & LEADS\cite{ref7} & TrialMind\cite{ref14} & ReviewCopilot\cite{ref55} & ASReview\cite{ref10} & BM25\cite{ref53} & \makecell[c]{Dense retrieval\\encoders\cite{ref42,ref43,ref54}} \\
\midrule
Epidemiological focus & \featyes & \featpart & \featpart & \featpart & \featno & \featno & \featpart \\
\addlinespace[4pt]\cmidrule(lr){1-8}\addlinespace[2pt]
\multicolumn{8}{c}{\textit{Workflow stages}} \\
Literature search & \featyes & \featyes & \featpart & \featno & \featno & \featpart & \featpart \\
Title and abstract screening & \featyes & \featyes & \featyes & \featyes & \featyes & \featyes & \featyes \\
Full-text processing & \featyes & \featpart & \featpart & \featpart & \featno & \featno & \featno \\
Data extraction & \featyes & \featyes & \featyes & \featno & \featno & \featno & \featno \\
Quantitative synthesis & \featyes & \featno & \featpart & \featno & \featno & \featno & \featno \\
\addlinespace[4pt]\cmidrule(lr){1-8}\addlinespace[2pt]
\multicolumn{8}{c}{\textit{Workflow integration and human review}} \\
Fully automated workflow & \featyes & \featno & \featno & \featno & \featno & \featno & \featno \\
Human oversight & \featyes & \featpart & \featyes & \featyes & \featyes & \featno & \featno \\
Review interface & \featyes & \featno & \featyes & \featpart & \featyes & \featno & \featno \\
\bottomrule
\end{tabular}
\par\vspace{0.35em}
\parbox{0.98\textwidth}{\footnotesize
For epidemiological focus, \featyes{} indicates a specific epidemiological focus, \featpart{} a related medical or biomedical scope, and \featno{} no domain-specific focus.
For workflow features, these symbols indicate reported support or evaluation, partial or adapted support, and features not reported, respectively.
Full-text processing includes acquisition, parsing, or screening.
TrialMind standardizes extracted outcomes for experts to aggregate in R\cite{ref14}.
A fully automated workflow runs from a given Boolean query through quantitative synthesis without intermediate human review.}
\endgroup
\end{table}

\end{document}